\documentclass[10pt,twocolumn,letterpaper]{article}

\usepackage[pagenumbers]{cvpr}

\usepackage{capt-of}

\usepackage{microtype}

\usepackage{xspace}
\usepackage{booktabs}
\usepackage{multirow}
\usepackage{pifont}
\usepackage{amssymb}

\newif\ifdraftmarks
\draftmarksfalse

\newcommand{\chk}[1]{\ifdraftmarks{\color{blue}#1}\else#1\fi}

\newcommand{\bench}{GESTO\xspace}
\newcommand{\pizerofive}{$\pi_{0.5}$\xspace}
\newcommand{\memzero}{Mem-0\xspace}
\newcommand{\cmark}{\ding{51}}
\newcommand{\xmark}{\ding{55}}
\newcommand{\pmark}{$\circ$}

\newcommand{\answers}{\mathcal{A}_\tau}

\definecolor{cvprblue}{rgb}{0.21,0.49,0.74}
\definecolor{gestoup}{rgb}{0.10,0.50,0.20}
\definecolor{gestodown}{rgb}{0.75,0.15,0.15}
\newcommand{\dup}[1]{\,{\scriptsize\textcolor{gestoup}{$\uparrow$#1}}}
\newcommand{\ddown}[1]{\,{\scriptsize\textcolor{gestodown}{$\downarrow$#1}}}
\usepackage[pagebackref,breaklinks,colorlinks,allcolors=cvprblue]{hyperref}

\title{GESTO: Can Robot Policies Act on What We Mean, Not Just What We Say?}

\author{
Zichen Wei$^{1*}$ \quad Rihong Yan$^{2*}$ \quad Ping Zhang$^{1\dagger}$ \quad Wulong Liu$^{2\dagger}$\\
Tingyu Ye$^{1}$ \quad Fang Li$^{1}$ \quad Shuai Tao$^{2}$ \quad Yuzheng Zhuang$^{2}$\\[0.4em]
$^{1}$South China University of Technology \qquad $^{2}$Beta Infinity\\[0.2em]
{\small $^{*}$Equal contribution \qquad $^{\dagger}$Corresponding authors}
}

\newif\ifsupplement
\supplementtrue
\newcommand{\suppref}[2]{\ifsupplement\cref{#1}\else Supp.\ #2\fi}

\begin{document}
\twocolumn[{
\renewcommand\twocolumn[1][]{#1}%
\maketitle
\begin{center}
  \centering
  \includegraphics[width=\linewidth]{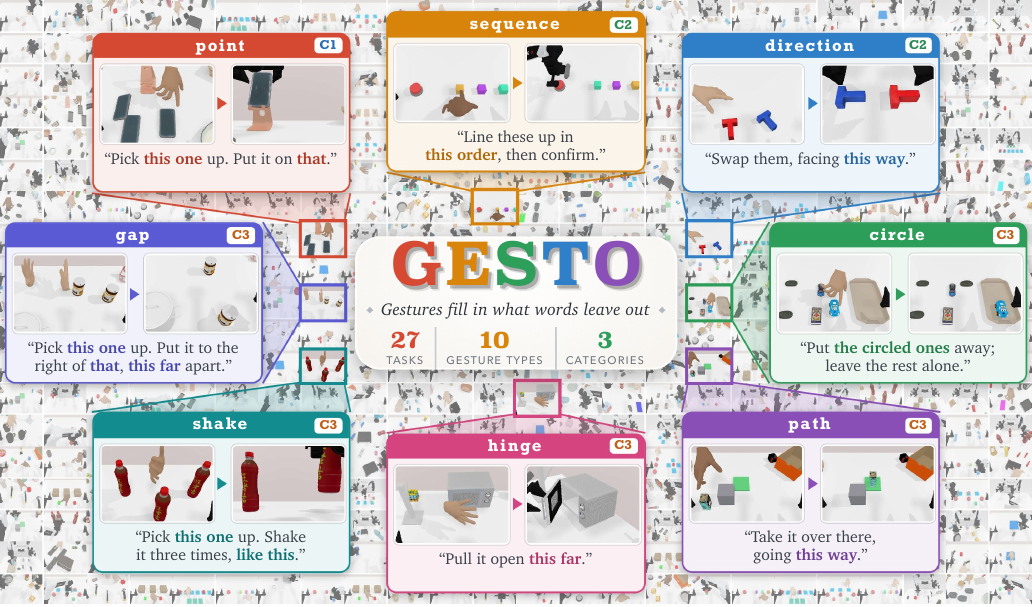}
  \captionof{figure}{\textbf{The words say what to do; the gesture says which one, in what order, which way, and how far.} Each card shows a gesture and the robot executing its answer after the hand has left; highlighted words are those the gesture resolves.}
  \label{fig:teaser}
\end{center}%
\vspace{2mm}
}]
\begin{abstract}
Human instructions are often multimodal: people pair words such as ``put that there'' with gestures specifying objects, step orders, sets, or motion constraints.
Because the gesture ends before the robot moves, a policy must interpret words and gesture together and retain the constraint until execution.
Standard benchmarks state the full task in words, hiding that most vision-language-action policies condition on their latest observation alone.
We introduce \bench, 27 simulated dual-arm tasks in which a rendered hand gesture supplies the object, order, set, or motion constraint left open by the words.
In each task, the words stay identical across answers, a scene is kept only when a scripted expert completes every checked answer from the same start, and trajectory-level detectors on nine diagnostic tasks score answer selection apart from execution.
Across eight policies, category success is at most 18.5\%, and standard-input \pizerofive chooses at chance on the diagnostic tasks.
Given three cached gesture keyframes, per-task fine-tuned \pizerofive chooses the gestured answer in 86.5\% of episodes, matches verbal specification, and follows swapped gestures; under delayed hand entry, it retains this gain with hand-aligned frames or varied-onset training.
When gesture frames are retained, fine-tuned \pizerofive reads them; standard policies fail because their inputs discard instructions that end before execution.
Code and benchmark will be made publicly available.
\end{abstract}
 \section{Introduction}
\label{sec:intro}

When people delegate a task, they rarely spell out every detail in words.
They say ``put this there'' or ``turn it this way'' and let a gesture specify the object, the order, or the amount.
A robot that shares a workspace with people should accept such instructions too, as Bolt's ``Put-that-there'' interface did decades ago~\cite{bolt1980put}.
The gesture is made while the instruction is given, and the hand withdraws before the robot moves so that it does not obstruct execution; many gestures, such as tracing a circle or showing how to shake, also unfold over time.
A policy that follows such instructions must therefore interpret what the words and the gesture convey together and retain it until the step that needs it.
Yet most vision-language-action (VLA) policies condition only on their latest observation~\cite{black2025pi05,hamlet2025,memoryvla2025}, so once the gesture leaves the frame, they lose the constraint it conveyed.

Existing manipulation benchmarks~\cite{liu2023libero,mees2022calvin,chen2025robotwin,zhang2024vlabench} do not test this ability.
They state the full task in the language instruction, so a policy can succeed without attending to any human cue.
Gesture-conditioned VLA policies~\cite{guo2026gesvla,give2026,edith2026} are each evaluated only on their authors' own real robot and tasks, mostly with pointing gestures, so there is no common test on which to compare them.
Benchmarks of human intent~\cite{watchact2026,hribench2026} study whether robots understand human actions or collaborate with people, but they do not make a gesture necessary in every task.
What is missing is a benchmark that evaluates all policies under the same conditions and tests whether each one actually uses the gesture to complete the task.
This test is meaningful only if the gesture is necessary for the correct choice.
If the scene or the words revealed the answer, a policy could succeed without using the gesture.

To meet both requirements, we introduce \bench (\cref{fig:teaser}), 27 simulated tasks for a dual-arm robot.
Each gesture accompanies a phrase of the instruction: the phrase states the action and marks the missing details with words such as \emph{this}, and the gesture supplies those details, called the \emph{answer}.
Only the two together specify the task.
The tasks fall into three categories of nine by answer type: \emph{Which object} (C1), where the hand points at one of three identical objects (``Pick this one up''); \emph{Order} (C2), where gestured choices or constraints must be held across steps (``Insert these two, in this order''); and \emph{Sets \& motion constraints} (C3), where it marks a set or indicates a motion constraint (``Pull it open this far'').
The rendered hand exits all views before the robot acts.

Our contributions are threefold:
\begin{enumerate}
  \item \textbf{\bench, a controlled benchmark for following instructions given in words and gestures.}
  It comprises 27 simulated tasks for a dual-arm robot, with 4,050 demonstrations, 3,240 evaluation episodes, and trajectory-level answer detectors on nine diagnostic tasks.
  \item \textbf{Counterfactual scene acceptance that controls scene shortcuts.}
  Answers are balanced within each task, the words are the same for every answer, and a scene is kept only if a scripted expert can execute every checked answer in it; scene-only predictors find no cue at least 20 points above chance on any of the 27 tasks.
  On the 20 tasks where all answers are checked and success checks are mutually exclusive, a gesture-blind policy cannot beat chance in expectation, and answer detectors score choices apart from task success (\cref{sec:benchmark}).
  \item \textbf{Controlled input diagnostics on per-task fine-tuned \pizerofive.}
  Across eight policies, category success is at most 18.5\%. On nine diagnostic tasks, \pizerofive chooses at chance with standard input, matches verbal specification given three gesture keyframes, and retains delayed gestures under hand-keyed frames or onset-varied training (\cref{sec:results}).
\end{enumerate}
 \section{Related Work}
\label{sec:related}

\paragraph{Language and gestures in human--robot interaction.}
Gestures often convey information left unspecified by speech~\cite{mcneill1992hand,kendon2004gesture}.
Bolt's ``Put-that-there''~\cite{bolt1980put} combined speech and pointing to resolve deictic references at a graphics interface, and subsequent work has studied joint grounding of language and gestures in human--robot interaction~\cite{matuszek2014deictic}.
YouRefIt and Ges3ViG study object grounding from language and pointing~\cite{chen2021yourefit,ges3vig2025}, CAESAR and EQA-MX add gaze and multiple viewpoints~\cite{islam2022caesar,islam2024eqamx}, and Pointing3D studies 3D object referral from pointing gestures~\cite{pointing3d2025}.
NatSGD~\cite{natsgd2024} pairs natural speech and gestures with robot demonstrations and evaluates the mapping from multimodal commands to task representations.
GIRAF~\cite{giraf2023} uses language-model reasoning to interpret gesture-language instructions and generate robot plans, with GestureInstruct evaluating reasoning across diverse gesture scenarios.
Language and gestures also guide video-generation planning~\cite{thisthat2024}, object search~\cite{legs2026}, and grounding for manipulation planning~\cite{migu2026}.

\paragraph{Gesture-conditioned policies and visual prompting.}
GesVLA~\cite{guo2026gesvla} selects gesture keyframes, encodes hand-pose features, and reuses gesture-conditioned representations during robot control.
GIVE~\cite{give2026} combines visual overlays of hand skeletons and pointing rays with gesture and task descriptions generated by a vision-language model.
EDITH~\cite{edith2026} uses a hierarchical policy to connect human egocentric observations, gaze, and language with robot actions.
Other approaches provide explicit visual references: DeicticVLA~\cite{deicticvla2026} converts user clicks into deictic masks, while Point-VLA~\cite{pointvla2025} conditions on bounding-box prompts, which a multimodal model can also predict from a person's pointing.
SignVLA~\cite{signvla2026} converts manual signs into language instructions for a downstream VLA policy.
Like policies using trajectory sketches~\cite{gu2023rttrajectory,sundaresan2024rtsketch}, human videos~\cite{jain2024vid2robot}, or multimodal prompts~\cite{jiang2022vima}, each evaluates its own interface and task suite; \bench compares policies on shared tasks from camera images alone.

\paragraph{Evaluating instruction grounding and human intent.}
VQA~v2 uses complementary image pairs to reduce language-only biases~\cite{goyal2017vqa2}, while single-modality baselines help expose shortcuts in multimodal evaluation~\cite{thomason2019shifting}.
InstructMove~\cite{instructmove2026} makes language necessary for selecting the intended action among multiple feasible alternatives.
WatchAct~\cite{watchact2026} separately evaluates reasoning over human-action videos, policy execution under oracle plans, and integrated task completion.
Spa-Bench~\cite{spabench2026} uses matched spatial and direct instructions to distinguish grounding difficulties from manipulation difficulties.
HRIBench~\cite{hribench2026} evaluates intent-aware collaboration across instruction, coordination, and disruptive-intervention scenarios.
Other work studies clarification for ambiguous instructions~\cite{ren2023knowno,ambik2025}, rejection of defective instructions~\cite{rationalvla2025}, and interpretation using prior human actions and scene context~\cite{wan2022handmethat}.

\paragraph{Manipulation and memory benchmarks.}
Common manipulation benchmarks evaluate language-conditioned execution across diverse robot tasks~\cite{liu2023libero,mees2022calvin,chen2025robotwin,chen2025robotwin2,zhang2024vlabench,li2024simpler,nasiriany2024robocasa}.
Memory-focused benchmarks introduce tasks whose correct actions depend on earlier observations, events, or task progress~\cite{rmbench2026,sam2act2025,mikasa2025,robomemarena2026}.
MEMOBench~\cite{memobench2026} further evaluates memory storage, update, and compression through process-level checkpoints.
History-aware VLAs address such dependencies via multi-frame context or explicit memory~\cite{memoryvla2025,hamlet2025,contextvla2025,cronusvla2025,memer2025,memoact2026}.
Whereas those benchmarks state tasks in text and test recall of past scene states or progress, \bench pairs deictic words with pre-execution gestures, controls scene shortcuts from identical starts, and scores choice apart from completion (\cref{tab:compare}).

\begin{table}[t]
  \centering
  \footnotesize
  \setlength{\tabcolsep}{2.0pt}
  \begin{tabular}{@{}lccccc@{}}
    \toprule
    & Gesture & Cue-screened & Beyond & Cue gone & Answer \\
    & in view & (all tasks) & pointing & at execution & scored \\
    \midrule
    LIBERO~\cite{liu2023libero} & \xmark & \xmark & \xmark & \xmark & \xmark \\
    RoboTwin 2.0~\cite{chen2025robotwin2} & \xmark & \xmark & \xmark & \xmark & \xmark \\
    RMBench~\cite{rmbench2026} & \xmark & \xmark & \xmark & \cmark & \xmark \\
    InstructMove~\cite{instructmove2026} & \xmark & \xmark & \xmark & \xmark & \pmark \\
    WatchAct~\cite{watchact2026} & \xmark & \xmark & \xmark & \cmark & \cmark \\
    Spa-Bench~\cite{spabench2026} & \xmark & \xmark & \xmark & \xmark & \cmark \\
    HRIBench~\cite{hribench2026} & -- & \xmark & \xmark & -- & \xmark \\
    \textbf{\bench (ours)} & \cmark & \cmark$^\ddagger$ & \cmark & \cmark & \cmark$^\ast$ \\
    \bottomrule
  \end{tabular}
  \caption{\textbf{Comparison with related benchmarks}, marked from each benchmark's paper.
  Gesture in view: a human gesture appears in the policy's cameras.
  Cue-screened (all tasks): every task omits the answer from the words and passes the 20-point scene-leakage screen (\cref{sec:protocol,sec:validity}); $^\ddagger$20/27 also satisfy the strict $1/|\answers|$ blind bound (\cref{sec:setting}).
  Beyond pointing: gestures also convey order, sets, or motion constraints.
  Cue gone at execution: the deciding cue has left view when the robot acts.
  Answer scored: choice scored apart from success ($^\ast$nine diagnostic tasks; \pmark~target reach only; --~unstated).}
  \label{tab:compare}
\end{table}
 \section{The \bench Benchmark}
\label{sec:benchmark}

\subsection{Problem setting}
\label{sec:setting}

Each episode has two phases.
In the \emph{instruction phase}, the robot stays still while rendered human hands enter its view and make one to three gestures, each timed to a phrase of an English instruction.
After the hands leave, the scene stays static for 24 frames (``Go ahead.''), and the robot acts in the \emph{execution phase}.
Phrase boundaries govern only the gesture timeline: at every step, a policy receives camera images, proprioception, and its task's full, constant instruction, \eg ``Pick this one up. Put it on that. Go ahead.''
Neither a policy's training data nor its inputs contain gesture labels, hand poses, or other structured gesture signals; the gesture appears only in the camera images.

An episode of task $\tau$ is $(s_0, a, h)$: initial scene $s_0$, \emph{answer} $a$ from the task's answer set $\answers$, which supplies what the instruction omits, and the hand $h \in \{\text{left}, \text{right}\}$ assigned to make the gestures.
The instruction string $\ell_\tau$ is identical across episodes of a task.
In \emph{Bread into skillet}, neither the roll layout $s_0$ nor the gesturing hand $h$ should hint which roll is intended, and all three rolls are requested equally often; formally,
\begin{equation}
  a \perp (s_0, h) \quad\text{and}\quad a \sim \mathrm{Uniform}(\answers),
  \label{eq:blind}
\end{equation}
where each answer has its own success check (object, order, set, or parameter bin) and post-gesture observations depend only on $s_0$, $\ell_\tau$, and the policy's actions.
Under \cref{eq:blind}, if scene acceptance checks all of $\answers$ and each trajectory passes at most one check, a gesture-blind policy has expected success at most $1/|\answers|$, the \emph{blind bound}.
Both conditions hold on 20 of the 27 tasks, including all nine tasks of the \emph{diagnostic subset} used for answer scoring and input ablations (\cref{sec:metrics,sec:setup}).
The other seven relax one condition: a trajectory can pass two checks (\emph{Place A left of B}, \emph{Place A right of B}, \emph{Blocks to mat and back}, \emph{Shake bottle}), or 12/18-answer acceptance checks only the scheduled answer plus a fixed subset ($\dagger$: \emph{Blocks to mat and back}, \emph{Put back block}, \emph{Rearrange blocks}, \emph{Rotate sign}; \cref{sec:protocol}).

\subsection{Tasks and gestures}
\label{sec:tasks}

\begin{figure*}[t]
  \centering
  \includegraphics[width=0.86\linewidth]{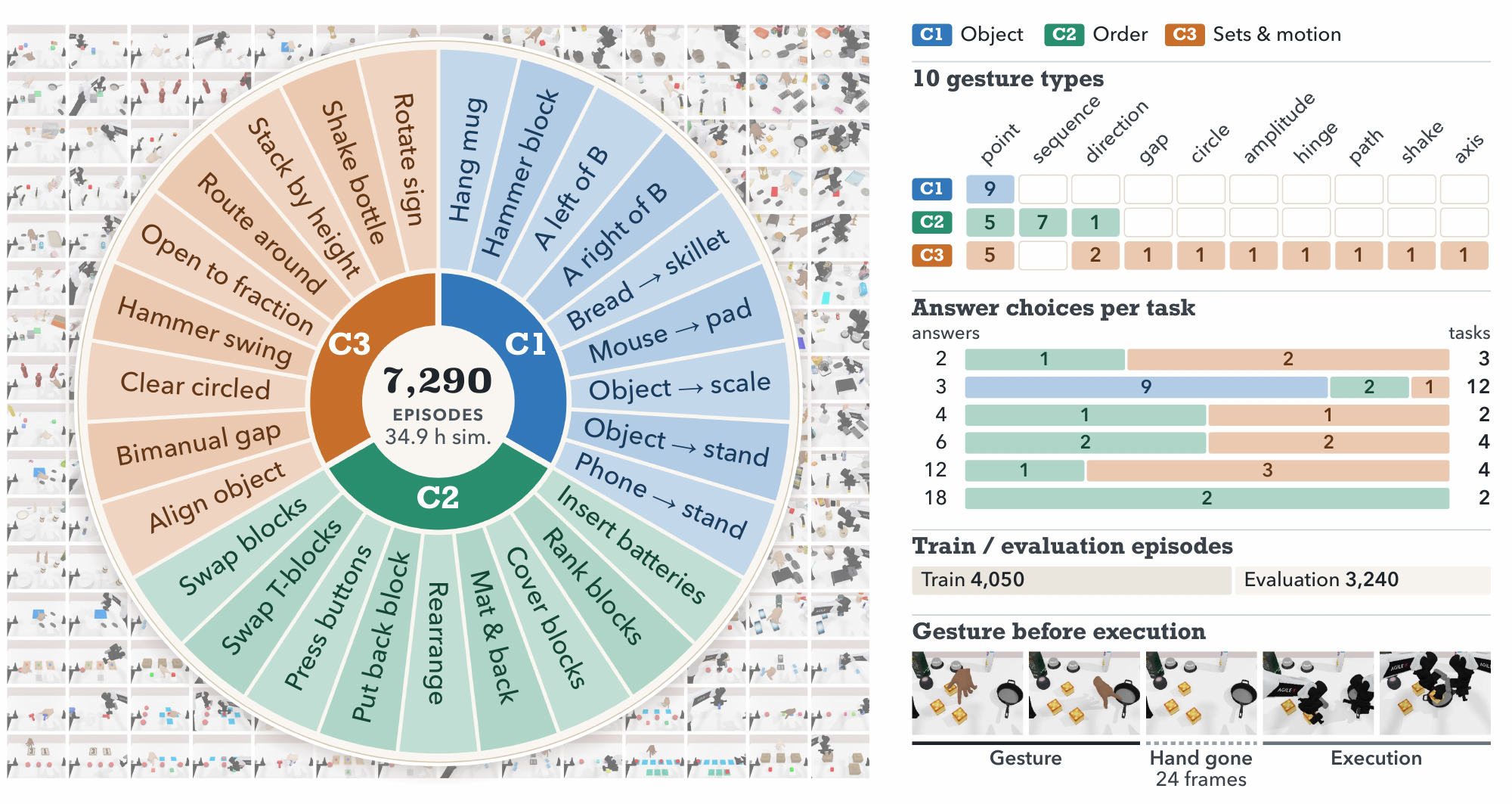}
  \caption{\textbf{The 27 tasks of \bench.} Left: three categories of nine tasks (7,290 episodes, 34.9\,h of simulated execution) over a mosaic of head-camera gesture and execution frames from these tasks. Right: gesture types per category (a task may use several), answer-set sizes (bars normalized per row; numbers are task counts), the train/evaluation split over disjoint scenes, and one \emph{Bread into skillet} demonstration whose hand leaves every camera 24 frames before execution.}
  \label{fig:stats}
\end{figure*}

\begin{figure*}[t]
  \centering
  \includegraphics[width=\linewidth]{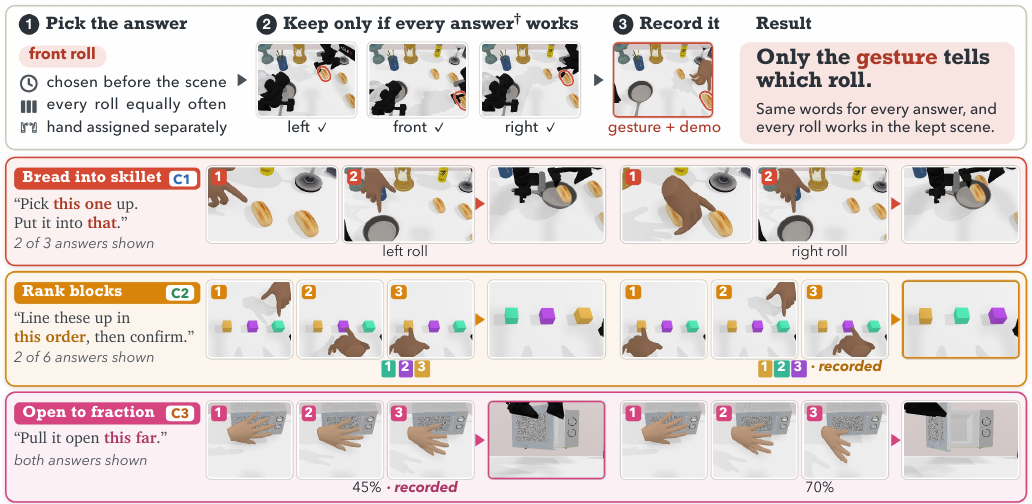}
  \caption{\textbf{Removing scene shortcuts.} Top: one episode of the first-row scene. A scene is kept only if the scripted expert completes every answer$^\dagger$ from the same start, so a hard-to-reach roll is not rejected more often when it is the answer and keeping a scene does not depend on the answer (\cref{eq:blind}); scene-only predictors beat chance by at most 10 points (\cref{sec:validity}). $^\dagger$Four tasks check only the scheduled answer and a fixed subset.
  Bottom: three accepted scenes, each shown for two answers (gesture frames, then the expert's result; swatches give the \emph{Rank blocks} order); outlined results are recorded (\emph{Bread into skillet}: front roll, top). Frames re-rendered above the $320 \times 240$ policy input resolution.}
  \label{fig:cf}
\end{figure*}

The 27 tasks form three categories of nine, defined by answer structure: an object (C1), choices or constraints held across steps (C2), or a set or a discretized motion constraint (C3) (\cref{fig:teaser,fig:stats}).
All tasks use the Aloha-AgileX dual-arm embodiment of RoboTwin~2.0~\cite{chen2025robotwin2} in SAPIEN~\cite{xiang2020sapien}, with 14-dimensional joint actions and four $320 \times 240$ cameras (head, two wrist, and front); \suppref{sec:supp_tasks}{Sec.~7} lists all tasks, instructions, and phase lengths.

\paragraph{C1: Which object.}
Nine tasks adapted from RoboTwin place three identical copies of the object to be grasped among ten distractors, so $|\answers| = 3$.
In \emph{Phone onto stand}, the instruction is ``Pick this one up. Put it on that.''; the hand points at one of the three phones and then at the stand, and the robot must put that phone on the stand.
In seven other tasks the second gesture also points at a unique destination, and in \emph{Hang mug} the second phrase is language only, so C1 isolates object choice.

\paragraph{C2: Order.}
Nine tasks adapted from RMBench~\cite{rmbench2026} have $|\answers|$ from 2 to 18, and the gestured choices must be kept across steps.
In \emph{Rank blocks} (``Line these up in this order, then confirm.''), the hand points at three blocks in turn, and the robot must line them up in that order and confirm.

\paragraph{C3: Sets \& motion constraints.}
Nine tasks specify an object set or a discretized motion constraint, often with a pointed object ($|\answers|$ from 2 to 12).
In \emph{Open to fraction}, the instruction is ``Pull it open this far.''; the hand turns like the microwave door to the target angle, and the robot must open the door to the matching fraction, 0.45 or 0.70.

The hand conveys the answers with the ten gesture types of \cref{fig:stats}, and a category can draw on several of them.
A rendered MANO hand~\cite{romero2017mano} makes each gesture in all cameras together with its phrase and leaves every camera 24 frames before execution.
This timeline is fixed per task and identical across answers (rendering details: \suppref{sec:supp_tasks}{Sec.~7}).

\subsection{Removing scene shortcuts}
\label{sec:protocol}

Correlations between answer and scene arise easily in generated data~\cite{geirhos2020shortcut}: a harder-to-reach target faces more rejections, an object settles differently for one answer, or a planner fails more often on one table side.
To remove them, \bench makes scene acceptance independent of the answer (\cref{fig:cf}).
A schedule fixed before collection assigns each episode an answer $a$, balanced within each task, and a hand $h$ drawn independently of $a$.
A candidate scene is accepted only if the scripted expert completes every checked answer from the same initial object poses (within $10^{-4}$\,m, $0.1^\circ$); one demonstration is then recorded for the scheduled answer.
On four of the tasks with 12 or 18 answers, marked $\dagger$ in \suppref{tab:supp_tasks}{Sec.~7}, the check covers the scheduled answer and a fixed subset of the others (leakage screen: \cref{sec:validity}).

After collection, we verify that each camera image stays unchanged, pixel for pixel, throughout the hand-free interval before execution, that recorded episodes match the schedule, and that answers are balanced against the assigned hand and, on every diagnostic task, the executing arm.
Training and evaluation scenes come from disjoint seed ranges, with 150 demonstrations and 120 evaluation episodes per task.

\subsection{Evaluation protocol}
\label{sec:metrics}

A \bench evaluation runs a policy on a fixed list of answer-balanced episodes per task.
Task success is judged on all 27 tasks by task-specific checks on the simulator state, which also inspect the executed trajectory for the route and amplitude tasks.
On the nine diagnostic tasks, a detector also maps the executed trajectory to an answer at a decision event (\suppref{sec:supp_events}{Sec.~12}), such as the copy grasped first in C1.
\emph{Coverage} is the fraction of all episodes with a detected answer; \emph{answer accuracy} is the fraction of detected answers that are correct, separating choice from execution; the \emph{correct-choice rate} is the fraction of all episodes with a correct detected answer ($50/60$, $45/50$, and $45/60$ when 60 episodes yield 50 detected choices, 45 correct, and $36/60$ successes).
On these tasks every event resolves the whole answer, so chance answer accuracy is $1/|\answers|$; a detected answer outside $\answers$ counts as wrong.
On expert replays of 64 evaluation scenes, two per answer per diagnostic task, every detector returned the executed answer.

We rank policies by task success on all 27 tasks; on the diagnostic subset, we also report the correct-choice rate, answer accuracy, and coverage.
Aggregates are equal-weight means over tasks (task macro) unless marked pooled.
Within a task we bootstrap episodes stratified by answer, with Wilson intervals where a rate is 0 or 1, and across tasks we report task counts out of nine.
The keyframe and language inputs of \cref{sec:setup} diagnose failures and are not ranked.

\subsection{Leakage screen and gesture decodability}
\label{sec:validity}

For \bench to measure gesture use, the answer must be unpredictable from the scene alone but readable once the gesture is seen.
We test both by predicting the answer on 120 held-out episodes per task: a \emph{leakage screen} on all 27 tasks and a \emph{decodability test} on the nine diagnostic tasks.
A prediction passes if its class-balanced accuracy is at least 20 percentage points above chance and its lower 95\% bound exceeds the best of three label-permutation runs.
This margin is at least twice the half-width of a 95\% interval at chance, so a passing prediction is clearly above chance.

The leakage screen looks for answer cues in the scene, using only inputs that never show the gesture: every camera's hand-free frames (raw pixels, pretrained features, or candidate-object crops) and anonymized simulator poses.
On the three diagnostic C1 tasks and \emph{Rank blocks}, where a position shortcut could hide, it predicts the answer's screen position.
No prediction passes: the largest excess over chance is 10.0 points, and no upper bound exceeds chance by more than 18.6 points.
With every upper bound below the margin, these predictors find no scene cue that large on any task.

Conversely, the answer is readable from three cached head-camera gesture keyframes (\emph{+KF}; \cref{sec:setup}).
Whereas a linear probe on the frozen pretrained \pizerofive encoder falls below the 20-point margin on at least two diagnostic C1 tasks (\suppref{sec:supp_probes}{Sec.~19}), logistic regression on the per-task fine-tuned \emph{+KF} vision encoder passes on all nine diagnostic tasks, with class-balanced accuracy from 58.2\% on \emph{Bread into skillet} to 100\% on six tasks.
Fine-tuning thus extracts answer features from the keyframes; \cref{sec:intervention} tests whether the policy acts on them.
 \section{Experimental Setup}
\label{sec:setup}

\begin{table}[t]
  \centering
  \scriptsize
  \setlength{\tabcolsep}{2.4pt}
  \resizebox{\columnwidth}{!}{%
  \begin{tabular}{@{}llll@{}}
    \toprule
    Suite & Tasks $\times$ ep. & Policies (steps) & Inputs / anchor \\
    \midrule
    Leaderboard (\cref{tab:board}) & $27 \times 120$ & 6 VLAs (20k); \pizerofive, \memzero (10k) & Latest obs.; \memzero frame-0 \\
    Core diag.\ (\cref{tab:main}) & $9 \times 60$ & \pizerofive (10k) & Std., \emph{+KF} (+swap), \emph{Lang.} \\
    3-task ctrl.\ (\cref{tab:main}) & $3 \times 60$ & \pizerofive, retrained \memzero (10k) & Hand-free, \emph{Even}; gesture anc. \\
    Onset delay (\cref{tab:retention}) & $9/3 \times 60$ & \pizerofive \emph{+KF} (9), \emph{Even} (3) & 0--90 delay; time vs.\ hand \\
    \bottomrule
  \end{tabular}%
  }
  \caption{\textbf{Experimental suites.} All models train on 150 demonstrations per task; diagnostic suites share 60 episodes per task.}
  \label{tab:suites}
\end{table}

\begin{table}[t]
  \centering
  \small
  \setlength{\tabcolsep}{5pt}
  \begin{tabular}{@{}lcccc@{}}
    \toprule
    Policy & C1 & C2 & C3 & Mean \\
    \midrule
    \pizerofive & 18.5 & 13.1 & 17.6 & 16.4 \\
    GR00T N1.7 & 4.7 & 1.4 & 11.1 & 5.7 \\
    \memzero & 2.6 & 6.4 & 5.9 & 5.0 \\
    DM0 & 4.3 & 1.7 & 7.4 & 4.4 \\
    ACT & 2.1 & 0.1 & 7.1 & 3.1 \\
    Fast-WAM & 3.1 & 2.1 & 4.0 & 3.1 \\
    GigaWorld-Policy & 3.7 & 0.0 & 0.4 & 1.4 \\
    X-VLA & 2.1 & 0.0 & 0.9 & 1.0 \\
    \bottomrule
  \end{tabular}
  \caption{\textbf{Task success of eight policies (\%)} across the 27 tasks (120 evaluation episodes per task, 1,080 per category); Mean is the average of the three category rates. Per-task counts: \suppref{sec:supp_board}{Sec.~11}.}
  \label{tab:board}
\end{table}

\begin{table*}[t]
  \centering
  \small
  \setlength{\tabcolsep}{4.2pt}
  \begin{tabular}{@{}lcccccccc@{}}
\toprule
 & Gesture & \multicolumn{3}{c}{Answer selection} & \multicolumn{4}{c}{Success} \\
\cmidrule(lr){3-5}\cmidrule(l){6-9}
Input & frames & Answer acc.\ / chance & Coverage & Correct choice & C1 & C2 & C3 & All [95\% CI] \\
\midrule
\multicolumn{9}{@{}l}{\textit{$\pi_{0.5}$, nine tasks}} \\
Standard & 0 & 30.3\,/\,32.4 & 82.0 & 25.6 & 17.2 & 11.1 & 26.1 & 18.1 [15.2, 21.3] \\
\emph{+KF} & 3 & 94.8\,/\,32.4 & 90.9 & 86.5\dup{60.9} & 65.6 & 78.9 & 68.3 & 70.9 [67.4, 74.4]\dup{52.8} \\
\emph{Language} & 0 & 89.2\,/\,32.4 & 87.0 & 78.5\dup{53.0} & 52.8 & 68.3 & 66.7 & 62.6 [59.1, 65.9]\dup{44.4} \\
\emph{+KF}, swapped gesture & 3 & 94.9\,/\,32.4 & 90.7 & 86.7\dup{61.1} & 67.2 & 74.4 & 69.4 & 70.4 [67.2, 73.7]\dup{52.2} \\
\midrule
\multicolumn{9}{@{}l}{\textit{$\pi_{0.5}$ and Mem-0, three-task subset}} \\
Standard & 0 & 27.2\,/\,33.3 & 71.1 & 20.6 & 18.3 & 3.3 & 18.3 & 13.3 [8.9, 18.3] \\
Hand-free control & 0 & 30.3\,/\,33.3 & 61.1 & 19.4\ddown{1.1} & 15.0 & 5.0 & 10.0 & 10.0 [6.1, 14.4]\ddown{3.3} \\
\emph{+KF} & 3 & 89.0\,/\,33.3 & 82.8 & 73.9\dup{53.3} & 63.3 & 50.0 & 53.3 & 55.6 [48.3, 62.8]\dup{42.2} \\
\emph{Even} & 3 & 84.2\,/\,33.3 & 80.6 & 68.3\dup{47.8} & 66.7 & 33.3 & 46.7 & 48.9 [42.2, 56.1]\dup{35.6} \\
\emph{Language} & 0 & 75.9\,/\,33.3 & 74.4 & 56.1\dup{35.6} & 46.7 & 23.3 & 36.7 & 35.6 [28.9, 42.8]\dup{22.2} \\
Mem-0, relocated anchor & 1+$\le$6 & 26.8 (8/28)\,/\,33.3 & 15.9 & 4.5 & 1.7 & 3.3 & 0.0 & 1.7 [0.0, 3.9] (3/175) \\
\midrule
\multicolumn{9}{@{}l}{\textit{Reference}} \\
Uniform ref.\ (nine tasks) & -- & -- & -- & -- & 33.3 & 22.2 & 41.7 & 32.4 \\
Uniform ref.\ (three tasks) & -- & -- & -- & -- & 33.3 & 16.7 & 50.0 & 33.3 \\
\bottomrule
\end{tabular}
   \caption{\textbf{Three gesture keyframes raise the answer accuracy of \pizerofive above chance, matching or exceeding \emph{Language}; hand-free frames give no reliable gain.} 60 answer-balanced episodes per task; task-macro means per block (the three-task block has one task per category). Answer accuracy is among detected answers; other rates are over all episodes. Gesture frames: inputs at execution start derived from hand-visible frames (\memzero: one anchor slot plus at most six of its 30 sliding feature slots). Conditions: \cref{sec:setup}; swapped gesture: \cref{sec:swap}. \memzero: 55 episodes on \emph{Open to fraction}; pooled counts in parentheses. Uniform ref.: $1/|\answers|$, the success of perfect execution with uniformly random answers. Arrows: change in points from Standard in the same block, computed before rounding.}
  \label{tab:main}
\end{table*}

\paragraph{Benchmark policies.}
\Cref{tab:suites} summarizes our four suites.
On all 27 tasks, we train eight XPolicyLab adapters~\cite{xpolicylab}: ACT~\cite{zhao2023act}, DM0~\cite{dm02026}, Fast-WAM~\cite{fastwam2026}, GigaWorld-Policy~\cite{gigaworld2026}, GR00T~N1.7~\cite{gr00tn17}, and X-VLA~\cite{zheng2025xvla} (20k steps), plus \pizerofive~\cite{black2025pi05} and \memzero~\cite{rmbench2026} (10k steps; \suppref{sec:supp_repro}{Sec.~17}).
Seven see only the latest observation, while leaderboard \memzero keeps 30 FIFO feature slots and its default frame-0 anchor; all are scored by task success on 120 episodes per task.

\paragraph{Diagnostic ablations.}
We study a nine-task \emph{diagnostic subset} (three per category, six gesture types, $2$--$6$ answers, fixed before training within the blind bound; \suppref{sec:supp_split}{Sec.~8}) and a nested \emph{three-task subset} (\emph{Bread into skillet}, \emph{Rank blocks}, \emph{Open to fraction}), all trained for 10k steps from pretrained weights (\suppref{tab:supp_policy_repro}{Sec.~17}).
\pizerofive reads latest head and wrist views per 50-step chunk; diagnostic \memzero is retrained on the three-task subset (head view, 30-step chunks, batch 448) with its anchor relocated from frame 0 to a task-fixed gesture frame (\suppref{tab:supp_keyframes}{Sec.~13}), as its 30 FIFO slots retain $\le 6$ gesture frames after the 24 hand-free frames and flush in chunk 1.
During the instruction phase, we feed every frame to the buffer without querying actions; execution runs full chunks up to $1.5\times$ the longest expert run.
All conditions share 60 episodes per task, balancing answers and setting fixed-rank rules (left-to-right, front-to-back, or distance) on C1 and \emph{Rank blocks} to chance.

Except in \emph{Language}, the instruction string is constant per task.
On all nine tasks, \pizerofive runs with
\textit{(i)} standard input;
\textit{(ii)} three cached head-camera gesture keyframes (\emph{+KF}; as in GesVLA~\cite{guo2026gesvla} without its gesture encoder, in extra $224 \times 224$ slots at task-fixed gesture times identical across answers); and
\textit{(iii)} the answer in words (\emph{Language}, \eg ``Pick up the initially leftmost hammer and hit the block with it.'').
On the three-task subset, we add
\textit{(iv)} a hand-free control (three frame-0 copies);
\textit{(v)} \emph{Even} ($1/4$, $1/2$, $3/4$ of the instruction phase);
\textit{(vi)} \emph{Even} retrained with delayed onset under time- and hand-keyed rules (\cref{sec:retention}); and relocated-anchor \memzero.

We compare conditions with answer-stratified paired bootstrap intervals over the shared episodes (one trained checkpoint per task and condition).
Answer accuracy uses the episodes covered in both conditions; since coverage can differ, we also report the correct-choice difference over all 60.
A difference is \emph{reliable} when its 95\% interval excludes zero.
The primary contrast is the paired answer-accuracy gain of \emph{+KF} over standard input, counted as the number of the nine tasks on which it is reliably positive.
The hand-free control tests whether extra image slots help.
\emph{+KF} and \emph{Language} count as equivalent in answer accuracy on a task if both are reliably above the standard input and the 95\% interval of their difference lies within $\pm 10$ points.
We fixed this plan before evaluating any \emph{+KF} model; \suppref{sec:supp_changes}{Sec.~9} lists every later change, including the revised \emph{Cover blocks} detector.
 \section{Results}
\label{sec:results}

\begin{figure*}[t]
  \centering
  \includegraphics[width=\linewidth]{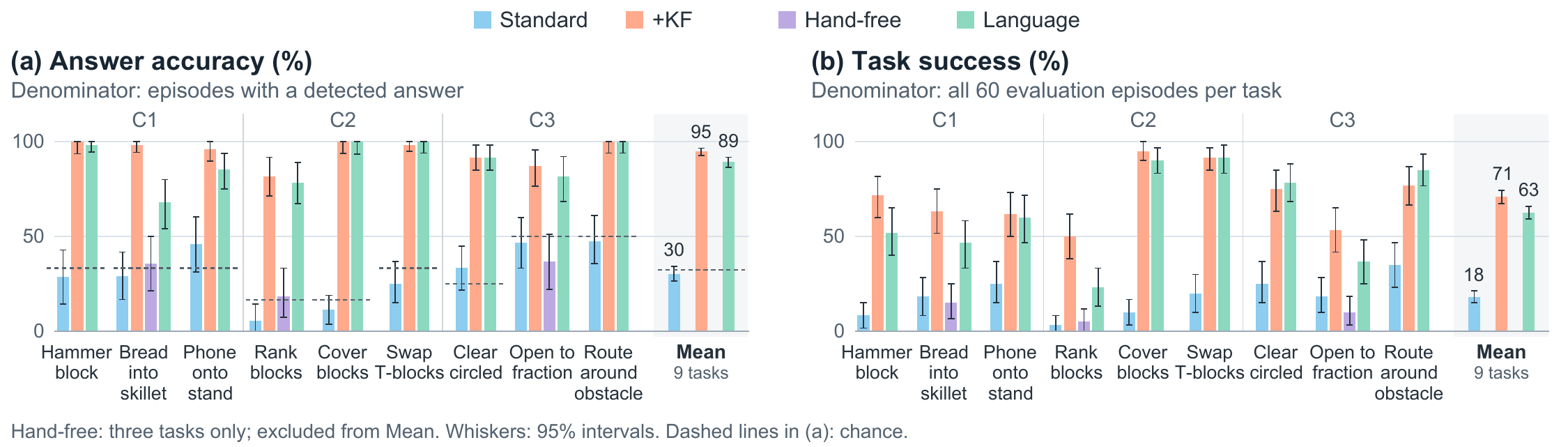}%
  \caption{\textbf{Three gesture keyframes raise the task-macro answer accuracy of \pizerofive from 30.3\% to 94.8\% among detected answers.} Nine diagnostic tasks, 60 evaluation episodes each. (a)~Answer accuracy among episodes with a detected answer; dashed lines: chance, $1/|\answers|$. (b)~Task success over all 60 episodes. Mean: equal-weight average over the nine tasks; whiskers: 95\% intervals over episodes. Coverage and \memzero: \cref{tab:main}.}
  \label{fig:ladder}
\end{figure*}

\subsection{Success stays low across eight policies}
\label{sec:board}
\label{sec:main}

\pizerofive succeeds most often in every category (18.5\%, 13.1\%, and 17.6\% on C1 to C3; \cref{tab:board}), and no other policy exceeds 11.1\% in any category or 5.7\% on average.
Seven of the eight see only their latest observation after the hand leaves: on the 20 blind-bounded tasks (\cref{eq:blind}), their observations carry no answer information, and across all 27 our leakage screen finds no scene shortcut (\cref{sec:validity}), yet success alone cannot separate wrong choices from failed execution.
The nine blind-bounded diagnostic tasks separate them: standard-input \pizerofive produces a detected answer in 82.0\% of episodes, yet its answer accuracy is 30.3\% vs.\ 32.4\% chance (\cref{tab:main}), with no task's 95\% interval wholly above chance.
\memzero averages 5.0\% on the 27-task board (\suppref{sec:supp_board}{Sec.~11}); retrained on three tasks with one relocated gesture anchor, whose static frame cannot encode multi-step or motion gestures once the FIFO flushes, it reaches a detected answer in 28/175 episodes (1.7\% success; 0/55 on \emph{Open to fraction}).
We therefore locate the loss on \pizerofive, the strongest executor, by separating reading the gesture from retaining it.

\subsection{Fine-tuned \pizerofive reads gesture keyframes}
\label{sec:intervention}
\label{sec:swap}

Three gesture keyframes remove the need to retain the gesture.
With them, \pizerofive rises from 25.6\% to 86.5\% correct-choice rate (94.8\% answer accuracy among detected answers) and from 18.1\% to 70.9\% success (\cref{fig:ladder,tab:main}).
The primary contrast, \emph{+KF} minus the standard input, is reliably positive on all nine tasks (36.8 to 88.0 points; lower bounds 21.1 to 80.0).
Because pointing is close-range, the target is often the candidate nearest the fingertip, which a policy could pick without reading the pointing direction; on the 33 C1 episodes in which the nearest candidate is not the target, \emph{+KF} selects the target in 25 of 27 covered episodes.
The hand-free control shows no reliable paired answer-accuracy gain over standard input ($+2.8$, $+8.3$, and $-5.4$ points), and \emph{+KF} exceeds it on all three tasks (lower bounds 28.6 to 51.4), so the gain comes from the gesture, not extra image slots.

Stating the answer in words (\emph{Language}) removes gesture decoding, though on identical copies it must still ground spatial relations such as ``initially leftmost.''
\emph{Language} reliably beats standard input on all nine tasks (33.3 to 87.2 points), and \emph{+KF} meets the 10-point equivalence criterion with \emph{Language} on six tasks (three with Newcombe intervals~\cite{newcombe1998paired}; \suppref{tab:supp_paired}{Sec.~10}); overall, \emph{+KF} leads by 5.5 points in answer accuracy [2.5, 8.6] and 8.0 in correct-choice rate [4.4, 11.5], chiefly on \emph{Bread into skillet} ($+32.6$) and \emph{Phone onto stand} ($+14.6$), where pointing directly singles out one copy.
Excluding \emph{Cover blocks}, whose detector was revised post hoc (\suppref{tab:supp_cover}{Sec.~12}), task-macro answer accuracy remains 32.7\%, 94.1\%, and 87.9\% for standard, \emph{+KF}, and \emph{Language}.
Almost no episode succeeds without a correct detected answer (1, 3, and 4 of 540, respectively: six uncovered in \suppref{tab:supp_uncovered}{Sec.~12}, plus one \emph{+KF} and one \emph{Language} episode on \emph{Phone onto stand} lifting another copy before placing the target); given one, 81.4\% of \emph{+KF} episodes succeed (pooled), vs.\ 70.3\% (standard) and 78.8\% (\emph{Language}).

\begin{figure}[!t]
  \centering
  \includegraphics[width=\columnwidth]{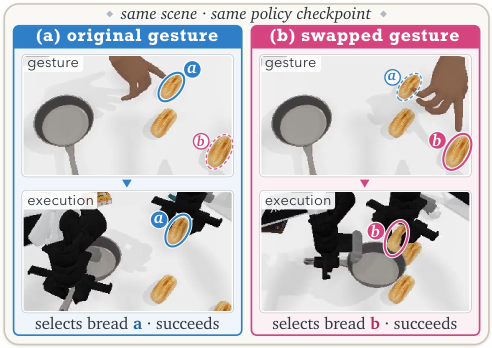}
  \caption{\textbf{The selected bread follows the swapped gesture.} A matched pair from the swap check on \emph{Bread into skillet} (episode 1): the same scene and checkpoint with the original gesture (a) and the swapped gesture (b). Top: the gesture; bottom: the policy's execution. Blue and magenta outlines mark bread $a$ and $b$. The policy selects $a$ under the original gesture and $b$ under the swapped gesture and completes the task in both cases.}
  \label{fig:gesture_swap}
\end{figure}

A gesture swap tests whether the choices follow the gesture itself: it re-renders the gesture for another answer in the same 60 scenes per task, with the reading criteria fixed before any swapped gesture was rendered; object layout, hand, instruction, and keyframe times are unchanged.
The same \emph{+KF} checkpoints select the new answer in 468 of 540 episodes (86.7\%; \cref{fig:gesture_swap}) and the original answer in 2.8\%, and 413 of the 467 episodes answered correctly under the original gesture (88.4\%) switch to the new answer.
Selecting the new answer is reliably above chance on eight of nine tasks (all but \emph{Open to fraction}, 60.0\% vs.\ 50.0\% chance; \suppref{tab:supp_kfswap}{Sec.~13}), and selecting the original answer is reliably below chance on all nine.
Given three cached keyframes, per-task fine-tuned \pizerofive reads the rendered gestures reliably.

\subsection{Retention under varied gesture onset (post hoc)}
\label{sec:retention}

\begin{table}[t]
  \centering
  \scriptsize
  \setlength{\tabcolsep}{2.4pt}
  \resizebox{\columnwidth}{!}{%
  \begin{tabular}{@{}lllccc@{}}
    \toprule
     & \multicolumn{2}{c}{Frame rule} & & & \\
    \cmidrule(lr){2-3}
    Checkpoint (tasks) & Train & Eval & Unrand. & Rand. & $\Delta$ [95\% CI] \\
    \midrule
    \emph{+KF}, fixed onset (9) & \emph{Fixed} & \emph{Fixed} & 86.5 & 53.0 & $-33.5$ [$-37.8, -29.3$] \\
    \emph{+KF}, fixed onset (9) & \emph{Fixed} & \emph{Entry} & 86.5 & 85.2 & $-1.3$ [$-3.3, 0.7$] \\
    \midrule
    \emph{Even}, fixed onset (3) & \emph{Length} & \emph{Length} & 68.3 & 45.6 & $-22.8$ [$-30.0, -15.6$] \\
    \emph{Even}, fixed onset (3) & \emph{Length} & \emph{Visible} & 68.3 & 61.1$^\star$ & $-7.2$ [$-13.3, -1.1$] \\
    \midrule
    \emph{Even}, delayed onset (3) & \emph{Length} & \emph{Length} & 66.1 & 62.2 & $-3.9$ [$-10.0, 2.2$] \\
    \emph{Even}, delayed onset (3) & \emph{Visible} & \emph{Visible} & 74.4 & 74.4 & $0.0$ [$0.0, 0.0$] \\
    \bottomrule
  \end{tabular}%
  }
  \caption{\textbf{Correct-choice rate (\%) under static onset delays (post hoc).} Unrand.: fixed timeline under Train rule; Rand.: 0--90 frame-0 copies under Eval rule; $\Delta$: Rand.\ $-$ Unrand.\ (\suppref{sec:supp_kfjit,sec:supp_kfmem}{Secs.~14--15}). $^\star$Un-retrained switch: \emph{Visible} picks identical frames at 0 and $>0$ delay.}
  \label{tab:retention}
\end{table}

Post hoc checks compare three-frame rules under one recipe (\cref{tab:retention}): on the fixed timeline, \emph{Even} (phase quarters) reaches 68.3\% correct choices on three tasks (vs.\ 73.9\% \emph{+KF}, $\Delta = -5.6$ [$-12.2, 0.6$], \suppref{tab:supp_kfu}{Sec.~13}; 20.6\% standard).

Prepending 0--90 static copies of frame 0 before hand entry (hashed by task and scene seed; \suppref{sec:supp_kfjit}{Sec.~14}) drops un-retrained time rules to 53.0\% (\emph{Fixed}, nine tasks) and 45.6\% (\emph{Length}).
With a static background and still robot, pixel difference from frame 0 detects the hand, keeping \emph{Entry} at 85.2\% (within $\pm 10$ points).
Because static copies shift the hand-visible interval by the exact delay, \emph{Visible} picks the same three images for any delay; its $-7.2$ gap on fixed-onset \emph{Even} (61.1\% vs.\ 68.3\% \emph{Length}) reflects switching from \emph{Length} to \emph{Visible} quarters without retraining, not delay variance.
Retraining \emph{Even} with 0--90-frame delays (\suppref{sec:supp_kfmem}{Sec.~15}) lifts \emph{Length} to 62.2\% ($\Delta = -3.9$), while \emph{Visible} cancels static delays (74.4\%, $\Delta = 0.0$); with static prepended frames, this tests delayed hand entry rather than retention across scene changes.

 \section{Conclusion}
\label{sec:conclusion}

\bench turns deictic word-and-gesture instructions into a controlled manipulation benchmark where counterfactual scene acceptance from identical starts controls scene shortcuts and trajectory detectors score answer selection apart from execution.
Across eight policies, category success stays at most 18.5\%: single-frame adapters discard the gesture before execution, and standard-input \pizerofive chooses at chance on the diagnostic subset.
Supplying three cached gesture keyframes lets per-task fine-tuned \pizerofive match verbal specification, follow swapped gestures, and tolerate static onset delays under hand-aligned frames or varied-onset training.
We will release the generator, data, and evaluation code; extending \bench to real human gestures, multi-task instructions, and built-in policy memory is the next step.
 \section*{LLM Usage Statement}
\chk{LLM assistants (Claude and GPT) helped write and debug code, and revise and review the text. }
The authors reviewed all LLM-assisted content and take full responsibility for it.
 {
    \small
    \bibliographystyle{ieeenat_fullname}
    \bibliography{references}
}

\ifsupplement
\clearpage
\maketitlesupplementary

\newcommand{\suppAuditCommit}{85ff90d}
\newcommand{\suppAuditCount}{40}
\newcommand{\suppAuditCurrent}{29}
\newcommand{\suppCollectionEpisodes}{7,290}
\newcommand{\suppCollectionTrain}{4,050}
\newcommand{\suppCollectionEval}{3,240}
\newcommand{\suppCollectionSplits}{54}
\newcommand{\suppHandoffEpisodes}{7,290}
\newcommand{\suppHandoffSplits}{54}
\newcommand{\suppHandoffFailed}{0}
\newcommand{\suppPiBatch}{64}
\newcommand{\suppPiOfficialBatch}{256}
\newcommand{\suppPiWorkers}{24}
\newcommand{\suppPiDecay}{30,000}
\newcommand{\suppPolicySteps}{10,000}
\newcommand{\suppMemDefaultBatch}{56}
\newcommand{\suppMemAnchorZero}{0}

\section{Task list}
\label{sec:supp_tasks}

\Cref{tab:supp_tasks} lists each task's gestures, answer count, chance level, instruction-phase length, and instruction; $\ast$ marks the diagnostic subset (\cref{sec:supp_split}).
We generate hand motion by gesture type: pointing approaches the target along the pointing ray, transitions between gestures are continuous, and each gesture ends with a short hold.
Each hand is rendered as a disembodied MANO triangle mesh (778 vertices, 1,538 faces, shape $\beta = 0$, unit adult scale, fixed diffuse skin RGB $(0.86, 0.66, 0.52)$, roughness $0.7$, metallic $0.0$) driven by 6-DoF wrist pose and five-finger curl via linear-blend skinning, added to SAPIEN as a collision-free visual entity under the scene's standard lighting across all four $320 \times 240$ cameras and removed 24 frames before execution.
On C1 tasks, the two look-alike clones share the target asset's exact mesh, texture, scale, and physical properties.
The instruction phase lasts 150 to 355 frames; its scripted timeline (gesture boundaries, hand exit, start command) is fixed per task and identical across answers.
We pause the simulator while the hand advances one pose per frame; during execution, we record a frame every 15 simulation steps of 4\,ms (60\,ms, 16.7\,Hz; the 34.9\,h total in \cref{fig:stats} counts execution frames only).
The blind bound of \cref{sec:setting} does not apply to the four $\dagger$ tasks or to \emph{Place A left of B}, \emph{Place A right of B}, \emph{Blocks to mat and back}, and \emph{Shake bottle}, where one trajectory can satisfy the success checks of two answers: on the first two, the success region holds two copies; \emph{Blocks to mat and back} checks only that the target mat was visited; and \emph{Shake bottle} does not check the other bottles.

\begin{table*}[h]
  \centering
  \scriptsize
  \begin{tabular}{@{}llp{3.2cm}cccp{5.2cm}@{}}
\toprule
Cat. & Task & Gesture(s) & $|\mathcal{A}|$ & Chance & Instr. frames & Instruction \\
\midrule
C1 & Hammer block$^\ast$ & point & 3 & 33.3 & 190 & \textit{Pick this one up. / Hit that with it.} \\
C1 & Hang mug & point & 3 & 33.3 & 185 & \textit{Pick this one up. / Hang it up.} \\
C1 & Place A left of B & point & 3 & 33.3 & 190 & \textit{Pick this one up. / Put it here.} \\
C1 & Place A right of B & point & 3 & 33.3 & 190 & \textit{Pick this one up. / Put it here.} \\
C1 & Bread into skillet$^\ast$ & point & 3 & 33.3 & 190 & \textit{Pick this one up. / Put it into that.} \\
C1 & Mouse onto pad & point & 3 & 33.3 & 190 & \textit{Pick this one up. / Put it on that.} \\
C1 & Object onto scale & point & 3 & 33.3 & 190 & \textit{Pick this one up. / Put it on that.} \\
C1 & Object onto stand & point & 3 & 33.3 & 190 & \textit{Pick this one up. / Put it on that.} \\
C1 & Phone onto stand$^\ast$ & point & 3 & 33.3 & 190 & \textit{Pick this one up. / Put it on that.} \\
\midrule
C2 & Insert batteries & sequence & 4 & 25.0 & 175 & \textit{Insert these two, in this order.} \\
C2 & Rank blocks$^\ast$ & sequence & 6 & 16.7 & 225 & \textit{Line these up in this order, then confirm.} \\
C2 & Cover blocks$^\ast$ & sequence & 6 & 16.7 & 290 & \textit{Put this one on that one. / Then this one on that one.} \\
C2 & Blocks to mat and back$^\dagger$ & point, sequence & 18 & 5.6 & 290 & \textit{Take these, in this order, / to that one and back.} \\
C2 & Press buttons & point, sequence & 2 & 50.0 & 355 & \textit{This many presses on that one, / this many on that one, / then confirm.} \\
C2 & Put back block$^\dagger$ & point & 12 & 8.3 & 190 & \textit{Put it there, / then press this one.} \\
C2 & Rearrange blocks$^\dagger$ & point, sequence & 18 & 5.6 & 355 & \textit{Put this one there, / press this, / then this one there.} \\
C2 & Swap T-blocks$^\ast$ & direction & 3 & 33.3 & 150 & \textit{Swap them, facing this way.} \\
C2 & Swap blocks & point, sequence & 3 & 33.3 & 240 & \textit{Swap these two, / then confirm.} \\
\midrule
C3 & Align object & point, direction & 12 & 8.3 & 215 & \textit{Pick this one up. / Put it on the pad, facing this way.} \\
C3 & Bimanual gap & point, gap & 6 & 16.7 & 240 & \textit{Pick this one up. / Put it to the right of that, this far apart.} \\
C3 & Clear circled$^\ast$ & circle & 4 & 25.0 & 240 & \textit{Put the circled ones away; leave the rest alone.} \\
C3 & Hammer swing & point, amplitude & 6 & 16.7 & 230 & \textit{Pick this one up. / Hit that once, swinging this far.} \\
C3 & Open to fraction$^\ast$ & hinge & 2 & 50.0 & 210 & \textit{Pull it open this far.} \\
C3 & Rotate sign$^\dagger$ & point, direction & 12 & 8.3 & 215 & \textit{This one, / turn it in place to face this way.} \\
C3 & Stack by height & axis & 3 & 33.3 & 150 & \textit{Arrange these like this.} \\
C3 & Shake bottle & point, shake & 12 & 8.3 & 320 & \textit{Pick this one up. / Shake it three times, like this.} \\
C3 & Route around obstacle$^\ast$ & path & 2 & 50.0 & 240 & \textit{Take it over there, going this way.} \\
\bottomrule
\end{tabular}
   \caption{\textbf{All 27 tasks.} $^\ast$: diagnostic subset. $|\mathcal{A}|$: number of answers; chance: $100/|\mathcal{A}|$ (\%), the uniform-answer reference, which is also the blind bound of \cref{sec:setting} on tasks whose trajectories pass at most one answer's success check and where scene acceptance checks all answers (non-$\dagger$ tasks); instruction frames: scheduled length of the instruction phase, fixed per task and identical across answers; $\dagger$: feasibility check on a fixed subset of answers. In the instructions, ``/'' separates gesture segments; every instruction ends with ``Go ahead.''}
  \label{tab:supp_tasks}
\end{table*}

\section{Diagnostic subset}
\label{sec:supp_split}

We fixed the nine tasks of the diagnostic subset before training any policy: three per category, excluding the seven tasks marked with $\dagger$ or with non-exclusive success checks, and spanning gesture types across the subset.
\Cref{tab:supp_split} compares the subset with the full benchmark.

\begin{table}[h]
  \centering
  \small
  \setlength{\tabcolsep}{5pt}
  \begin{tabular}{@{}lcc@{}}
    \toprule
    & Diagnostic subset & All tasks \\
    \midrule
    Tasks per category & 3 & 9 \\
    Answers per task & 2--6 & 2--18 \\
    Gesture types & 6 & 10 \\
    $\dagger$ tasks & 0 & 4 \\
    Non-exclusive success checks & 0 & 4 \\
    Uniform-answer reference C1 (\%) & 33.3 & 33.3 \\
    Uniform-answer reference C2 (\%) & 22.2 & 21.6 \\
    Uniform-answer reference C3 (\%) & 41.7 & 24.1 \\
    Uniform-answer reference, all (\%) & 32.4 & 26.3 \\
    \bottomrule
  \end{tabular}
  \par\smallskip
  {\scriptsize\setlength{\tabcolsep}{3pt}%
\begin{tabular}{@{}lcccc@{}}
\toprule
Set & Tasks & Mean BA & Mean $\Delta$ & Max $\Delta$ \\
\midrule
Diagnostic subset & 9 & 37.0 & 4.5 & 7.8 \\
All tasks & 27 & 30.0 & 3.6 & 10.0 \\
\bottomrule
\end{tabular}
 }
  \caption{\textbf{Diagnostic subset and full benchmark.} The subset omits the amplitude, axis, gap, and shake gestures. BA is the class-balanced accuracy of predicting the answer from the scene, using the best input and classifier per task from \cref{tab:supp_blind}. Mean BA and mean excess $\Delta$ above uniform chance are task-macro averages; max $\Delta$ is the largest task excess, in percentage points. Both sets use the labels in the main block of \cref{tab:supp_blind}; \cref{tab:supp_lang_prompts} lists the \emph{Language}-condition instruction templates on the nine diagnostic tasks.}
  \label{tab:supp_split}
\end{table}

\begin{table*}[t]
  \centering
  \scriptsize
  \begin{tabular}{@{}llp{12.0cm}@{}}
    \toprule
    Cat. & Task & \emph{Language} instruction template \\
    \midrule
    C1 & Hammer block & \textit{Pick up the \{pos\} hammer and hit the block with it.} \\
    C1 & Bread into skillet & \textit{Put the \{pos\} bread into the skillet.} \\
    C1 & Phone onto stand & \textit{Put the \{pos\} phone onto the phone stand.} \\
    C2 & Rank blocks & \textit{Arrange the blocks from left to right in the order the \{p$_1$\} block, the \{p$_2$\} block, the \{p$_3$\} block, then press the button.} \\
    C2 & Cover blocks & \textit{Put the \{c$_1$\} cover over the \{left/right\} block, then the \{c$_2$\} cover over the \{left/right\} block.} \\
    C2 & Swap T-blocks & \textit{Swap the two T blocks and orient both to face \{right / forward / left\}.} \\
    C3 & Clear circled & \textit{Put only \{item(s)\} into the tray and leave all other objects in place.} \\
    C3 & Open to fraction & \textit{Open the microwave door to \{45 / 70\} percent of its full opening range.} \\
    C3 & Route around obstacle & \textit{Carry the tea box to the target pad around the side of the obstacle \{closer to / farther from\} the robot.} \\
    \bottomrule
  \end{tabular}
  \caption{\textbf{\emph{Language}-condition templates on the nine diagnostic tasks.} Placeholders \texttt{\{pos\}}, \texttt{\{p$_i$\}}, and \texttt{\{c$_i$\}} take values in \{\textit{initially leftmost}, \textit{initially middle}, \textit{initially rightmost}\} by sorting the three candidates or lids along world $x$ in the initial scene. On \emph{Clear circled}, each target in \texttt{\{item(s)\}} (one item or two joined by \textit{and}) is formatted as \textit{the $\langle$pack of playing cards $|$ toy car $|$ computer mouse$\rangle$ initially $\langle$rightmost $|$ second\dots fifth from the right$\rangle$} among all scene objects of that category.}
  \label{tab:supp_lang_prompts}
\end{table*}

\section{Changes to the analysis plan}
\label{sec:supp_changes}
We fixed the analysis plan before evaluating any \emph{+KF} or hand-free model; it is archived with the code.
Later changes, in order:
\begin{enumerate}
  \item Before training any \emph{+KF} or hand-free model: to save compute, we reduced the hand-free control from nine tasks to three, changed the primary contrast from \emph{+KF} minus the control to \emph{+KF} minus the standard input, and moved \memzero last.
  \item Early in the first standard-input evaluation: we reselected the 60-episode subsets from scenes and answers alone to balance target position as well as answers, and discarded the 20 episodes already run.
  \item Before any prediction from a \emph{+KF} model: we updated the encoder predictor to score class-balanced accuracy, as the plan required; the script had computed only plain accuracy.
  \item Of two rules for extending training to 20,000 steps, we canceled the one comparing 5,000- and 10,000-step \emph{Language} checkpoints on three tasks to save evaluation time. At that point, we had seen 10,000-step results for the standard input on five tasks and for \emph{Language} on two tasks, and no \emph{+KF} or hand-free results. We kept the other rule (fewer than five of nine tasks with \emph{Language} reliably above the standard input), which was not triggered.
  \item We added the \emph{Cover blocks} detector rule (\cref{tab:supp_events}) after seeing standard-input results on the first 27 episodes of that task and \emph{+KF} results on three other tasks, before any \emph{Language}, \emph{+KF}, or hand-free result on \emph{Cover blocks}.
  \item After the primary results: the exploratory keyframe-timing check, which shifts all three keyframes 8 frames earlier or later and evaluates the same trained \emph{+KF} models. It is not part of the prespecified statistical decision rules (called \emph{readings} in \cref{sec:supp_pertask}).
  \item One \memzero evaluation worker on \emph{Open to fraction} stalled in the renderer; we report the 55 completed episodes and compare \memzero with the standard input on those episodes. No \pizerofive number changes.
  \item After the primary results: position labels for the scene-only predictors on the six other C1 tasks, and the maximum share of position rules not balanced by the 60-episode subsets (we dropped object height because the three candidates rest on the table at equal height, so a height ranking reflects only tie-breaking).
  \item After the primary results: an evenly spaced keyframe control (\emph{Even}) on \emph{Bread into skillet}, \emph{Rank blocks}, and \emph{Open to fraction}, retrained with the three keyframes at one quarter, one half, and three quarters of the instruction phase instead of the per-task times; we fixed these frames before training any of these models (\cref{tab:supp_kfu}).
  \item After the primary results: the answer-swap check (\cref{tab:supp_kfswap}), which re-renders the gesture for another answer in the same scenes and evaluates the same trained \emph{+KF} models. We fixed the swapped answer (the next one after the original in a fixed order) and the readings (follow or keep rate above chance by its Wilson lower bound) before generating any swapped gesture.
  \item After the primary results: the description of uncovered episodes in \cref{tab:supp_uncovered} (contact and object displacement from per-step records), which is descriptive and not part of the readings.
  \item After the main and swap results: the gesture-timing randomization (\cref{sec:supp_kfjit}), which inserts 0 to 90 hand-free frames before the hand enters and evaluates the same trained \emph{+KF} and \emph{Even} models under four frame rules. We fixed the readings (paired task-macro correct-choice difference; a decrease when the interval lies below zero, and within the 10-point margin when it lies within $\pm 10$ points) and the hand-entry detector before evaluating any randomized episode; we then changed the per-task reference entry frame from a single value to the low median over the training demonstrations after sampled demonstrations showed entry frames varying by several frames within a task (\cref{tab:supp_kfjit}).
  \item After the timing-randomization results: \emph{Even} retrained on the three-task subset with randomized gesture onset under the time-keyed and hand-keyed frame rules (\cref{sec:supp_kfmem}). We fixed the training delays, both frame rules, the evaluation episodes and delays, and the readings (the paired differences of \cref{sec:supp_kfjit}, plus the hand-keyed minus time-keyed difference under randomized timing) before training either model (\cref{tab:supp_kfmem}).
\end{enumerate}

\section{Per-task results}
\label{sec:supp_pertask}
\Cref{tab:supp_pertask} reports answer accuracy, coverage, and success for each evaluated policy, input condition, and task, including \memzero; \cref{tab:supp_paired} reports the paired contrasts.

\begin{table*}[h]
  \centering
  \scriptsize
\begin{tabular}{@{}lllccc@{}}
\toprule
Cat. & Task & Input & Answer acc. [95\% CI] (correct/covered) & Coverage & Success [95\% CI] (succ./n) \\
\midrule
C1 & Hammer block & Standard & 28.6 [14.3, 42.9] (10/35) & 58.3 & 8.3 [1.7, 15.0] (5/60) \\
C1 & Hammer block & \emph{+KF} & 100.0 [93.6, 100.0] (56/56) & 93.3 & 71.7 [60.0, 81.7] (43/60) \\
C1 & Hammer block & Language & 98.1 [94.4, 100.0] (53/54) & 90.0 & 51.7 [40.0, 65.0] (31/60) \\
C1 & Bread into skillet & Standard & 29.2 [16.7, 41.7] (14/48) & 80.0 & 18.3 [8.3, 28.3] (11/60) \\
C1 & Bread into skillet & Hand-free & 35.7 [21.4, 50.0] (15/42) & 70.0 & 15.0 [6.7, 25.0] (9/60) \\
C1 & Bread into skillet & \emph{+KF} & 98.1 [94.3, 100.0] (52/53) & 88.3 & 63.3 [51.7, 75.0] (38/60) \\
C1 & Bread into skillet & Language & 68.0 [54.0, 80.0] (34/50) & 83.3 & 46.7 [33.3, 58.3] (28/60) \\
C1 & Bread into skillet & Mem-0 & 45.5 [27.3, 63.6] (5/11) & 18.3 & 1.7 [0.0, 5.0] (1/60) \\
C1 & Phone onto stand & Standard & 45.8 [31.2, 60.4] (22/48) & 80.0 & 25.0 [15.0, 36.7] (15/60) \\
C1 & Phone onto stand & \emph{+KF} & 95.9 [89.8, 100.0] (47/49) & 81.7 & 61.7 [50.0, 73.3] (37/60) \\
C1 & Phone onto stand & Language & 85.4 [75.0, 93.8] (41/48) & 80.0 & 60.0 [46.7, 71.7] (36/60) \\
C2 & Rank blocks & Standard & 5.7 [0.0, 14.3] (2/35) & 58.3 & 3.3 [0.0, 8.3] (2/60) \\
C2 & Rank blocks & Hand-free & 18.5 [7.4, 33.3] (5/27) & 45.0 & 5.0 [0.0, 11.7] (3/60) \\
C2 & Rank blocks & \emph{+KF} & 81.6 [71.4, 91.8] (40/49) & 81.7 & 50.0 [38.3, 61.7] (30/60) \\
C2 & Rank blocks & Language & 78.3 [67.4, 89.1] (36/46) & 76.7 & 23.3 [13.3, 33.3] (14/60) \\
C2 & Rank blocks & Mem-0 & 18.2 [9.1, 27.3] (2/11) & 18.3 & 3.3 [0.0, 8.3] (2/60) \\
C2 & Cover blocks & Standard & 11.3 [3.8, 18.9] (6/53) & 88.3 & 10.0 [3.3, 16.7] (6/60) \\
C2 & Cover blocks & \emph{+KF} & 100.0 [93.7, 100.0] (57/57) & 95.0 & 95.0 [90.0, 100.0] (57/60) \\
C2 & Cover blocks & Language & 100.0 [93.4, 100.0] (54/54) & 90.0 & 90.0 [83.3, 96.7] (54/60) \\
C2 & Swap T-blocks & Standard & 25.0 [15.0, 36.7] (15/60) & 100.0 & 20.0 [10.0, 30.0] (12/60) \\
C2 & Swap T-blocks & \emph{+KF} & 98.3 [95.0, 100.0] (59/60) & 100.0 & 91.7 [85.0, 96.7] (55/60) \\
C2 & Swap T-blocks & Language & 100.0 [94.0, 100.0] (60/60) & 100.0 & 91.7 [83.3, 98.3] (55/60) \\
C3 & Clear circled & Standard & 33.3 [21.7, 45.0] (20/60) & 100.0 & 25.0 [15.0, 36.7] (15/60) \\
C3 & Clear circled & \emph{+KF} & 91.7 [85.0, 98.3] (55/60) & 100.0 & 75.0 [63.3, 85.0] (45/60) \\
C3 & Clear circled & Language & 91.7 [85.0, 98.3] (55/60) & 100.0 & 78.3 [68.3, 88.3] (47/60) \\
C3 & Open to fraction & Standard & 46.7 [33.3, 60.0] (21/45) & 75.0 & 18.3 [10.0, 28.3] (11/60) \\
C3 & Open to fraction & Hand-free & 36.6 [22.0, 51.2] (15/41) & 68.3 & 10.0 [3.3, 18.3] (6/60) \\
C3 & Open to fraction & \emph{+KF} & 87.2 [76.6, 95.7] (41/47) & 78.3 & 53.3 [41.7, 65.0] (32/60) \\
C3 & Open to fraction & Language & 81.6 [68.4, 92.1] (31/38) & 63.3 & 36.7 [25.0, 48.3] (22/60) \\
C3 & Open to fraction & Mem-0 & 16.7 [0.0, 33.3] (1/6) & 10.9 & 0.0 [0.0, 6.5] (0/55) \\
C3 & Route around obstacle & Standard & 47.5 [35.6, 61.0] (28/59) & 98.3 & 35.0 [23.3, 46.7] (21/60) \\
C3 & Route around obstacle & \emph{+KF} & 100.0 [94.0, 100.0] (60/60) & 100.0 & 76.7 [66.7, 86.7] (46/60) \\
C3 & Route around obstacle & Language & 100.0 [94.0, 100.0] (60/60) & 100.0 & 85.0 [76.7, 93.3] (51/60) \\
\bottomrule
\end{tabular}
   \caption{\textbf{Per-task results on the diagnostic subset.} Answer accuracy is over covered episodes; coverage and success use the evaluated count $n$. The Mem-0 run on \emph{Open to fraction} uses its completed episodes; the other runs use the full evaluation set. Intervals are answer-stratified bootstrap intervals, or Wilson intervals when a rate is 0 or 1. Only evaluated conditions appear, and none has zero coverage. With the standard input, no task's answer-accuracy interval lies wholly above chance (unadjusted two-sided exact binomial tests: smallest $p=0.09$).}
  \label{tab:supp_pertask}
\end{table*}

\begin{table*}[h]
  \centering
\begingroup\scriptsize\setlength{\tabcolsep}{3pt}
\begin{tabular}{@{}llccccc@{}}
\toprule
Task & Contrast & $\Delta A$ [B] & $n$ & $a/b$ & N interval & $\Delta C_{60}$ [B] \\
\midrule
Hammer block & K--S & +71.9 [56.2, 87.5] & 32 & 23/0 & [51.6, 84.4] & +76.7 [65.0, 88.3] \\
 & L--S & +69.7 [51.5, 84.8] & 33 & 24/1 & [46.1, 82.8] & +71.7 [58.3, 83.3] \\
 & L--K & -2.0 [-5.9, 0.0] & 51 & 0/1 & [-10.3, 5.2] & -5.0 [-15.0, 3.4] \\
\addlinespace[2pt]
Bread into skillet & K--S & +72.1 [60.5, 83.7] & 43 & 31/0 & [54.5, 82.9] & +63.3 [48.3, 76.7] \\
 & L--S & +37.5 [22.5, 52.5] & 40 & 16/1 & [18.9, 52.1] & +33.3 [20.0, 46.7] \\
 & L--K & -32.6 [-47.8, -17.4] & 46 & 1/16 & [-47.4, -16.7] & -30.0 [-45.0, -15.0] \\
\addlinespace[2pt]
Phone onto stand & K--S & +42.5 [25.0, 60.0] & 40 & 18/1 & [23.9, 57.9] & +41.7 [26.7, 55.0] \\
 & L--S & +33.3 [12.8, 53.8] & 39 & 18/5 & [10.0, 52.3] & +31.7 [15.0, 48.3] \\
 & L--K & -14.6 [-26.8, -2.4] & 41 & 1/7 & [-29.1, -0.9] & -10.0 [-25.0, 3.4] \\
\addlinespace[2pt]
Rank blocks & K--S & +72.4 [55.2, 86.2] & 29 & 21/0 & [49.2, 84.3] & +63.3 [51.7, 75.0] \\
 & L--S & +69.2 [53.8, 84.6] & 26 & 18/0 & [44.9, 82.8] & +56.7 [43.3, 70.0] \\
 & L--K & -2.4 [-7.1, 0.0] & 42 & 0/1 & [-10.6, 5.4] & -6.7 [-16.7, 3.3] \\
\addlinespace[2pt]
Cover blocks & K--S & +88.0 [80.0, 96.0] & 50 & 44/0 & [74.2, 94.4] & +85.0 [76.7, 93.3] \\
 & L--S & +87.2 [78.7, 93.6] & 47 & 41/0 & [72.7, 94.0] & +80.0 [70.0, 88.3] \\
 & L--K & +0.0 [0.0, 0.0] & 52 & 0/0 & [-6.9, 6.9] & -5.0 [-13.3, 3.3] \\
\addlinespace[2pt]
Swap T-blocks & K--S & +73.3 [61.7, 83.3] & 60 & 44/0 & [59.1, 82.7] & +73.3 [61.7, 83.3] \\
 & L--S & +75.0 [65.0, 85.0] & 60 & 45/0 & [61.4, 84.2] & +75.0 [65.0, 85.0] \\
 & L--K & +1.7 [0.0, 5.0] & 60 & 1/0 & [-4.5, 8.9] & +1.7 [0.0, 5.0] \\
\addlinespace[2pt]
Clear circled & K--S & +58.3 [45.0, 71.7] & 60 & 37/2 & [42.1, 70.1] & +58.3 [45.0, 71.7] \\
 & L--S & +58.3 [46.7, 70.0] & 60 & 35/0 & [43.6, 69.3] & +58.3 [45.0, 70.0] \\
 & L--K & +0.0 [-10.0, 10.0] & 60 & 5/5 & [-11.2, 11.2] & +0.0 [-10.0, 10.0] \\
\addlinespace[2pt]
Open to fraction & K--S & +36.8 [21.1, 52.6] & 38 & 15/1 & [17.8, 52.4] & +33.3 [18.3, 48.3] \\
 & L--S & +36.4 [21.2, 54.5] & 33 & 12/0 & [17.7, 51.8] & +16.7 [3.3, 30.0] \\
 & L--K & +0.0 [-15.6, 15.6] & 32 & 3/3 & [-17.0, 17.0] & -16.7 [-31.7, -1.7] \\
\addlinespace[2pt]
Route around obstacle & K--S & +52.5 [40.7, 64.4] & 59 & 31/0 & [38.6, 64.7] & +53.3 [41.6, 66.7] \\
 & L--S & +52.5 [40.7, 64.4] & 59 & 31/0 & [38.6, 64.7] & +53.3 [41.7, 65.0] \\
 & L--K & +0.0 [0.0, 0.0] & 60 & 0/0 & [-6.0, 6.0] & +0.0 [0.0, 0.0] \\
\bottomrule
\end{tabular}
\endgroup
   \caption{\textbf{Paired contrasts per task.} K: \emph{+KF}; S: Standard; L: \emph{Language}. $\Delta A$: difference in answer accuracy on the $n$ episodes covered in both conditions, with a paired answer-stratified bootstrap interval (B, 4000 resamples) and a Newcombe paired score interval (N); $a/b$: episodes where only the first or only the second condition is correct. $\Delta C_{60}$: difference in correct-choice rate over all 60 episodes, with episodes without a detected answer counted as wrong. All values are in percentage points. Readings use the bootstrap intervals, as fixed in advance; with Newcombe intervals, reading (3) holds on three tasks.}
  \label{tab:supp_paired}
\end{table*}

\paragraph{Readings and fraction of the gap closed.}
Before evaluating any \emph{+KF} model, we fixed five readings per task, applied in order: (1) \emph{Language} not reliably above the standard input: no conclusion; (2) \emph{Language} reliably above the standard input and \emph{+KF}, \emph{+KF} not above the standard input: keyframe gain undetermined; (3) both reliably above the standard input and \emph{Language} minus \emph{+KF} within $[-10, 10]$ points: equivalent within that margin; (4) both above the standard input and \emph{Language} reliably above \emph{+KF}: keyframes help but not enough; (5) otherwise inconclusive. Counting episodes without a detected answer as wrong, or using Newcombe's paired score interval, reading (3) holds on three of the six tasks each.
Reading (3) applies to \emph{Hammer block}, \emph{Rank blocks}, \emph{Cover blocks}, \emph{Swap T-blocks}, \emph{Clear circled}, and \emph{Route around obstacle}, and reading (5) to the other three.
On the reading (3) tasks, the fraction of the gap closed, $(A_{\mathrm{KF}} - A_{\mathrm{std}})/(A_{\mathrm{lang}} - A_{\mathrm{std}})$ on episodes covered in all three conditions, is 1.05 [1.00, 1.19] ($n=30$), 1.00 [1.00, 1.00] ($n=25$), 1.00 [1.00, 1.00] ($n=45$), 0.98 [0.93, 1.00] ($n=60$), 1.00 [0.83, 1.18] ($n=60$), and 1.00 [1.00, 1.00] ($n=59$), in that order; on each of these sets \emph{Language} is reliably above the standard input.
Degenerate intervals arise when the two models never disagree on an episode.

\begin{table*}[h]
  \centering
  \scriptsize

\begingroup\scriptsize\setlength{\tabcolsep}{3pt}
\begin{tabular}{@{}lcccc@{}}
\toprule
\multicolumn{5}{c}{(a) Full held-out set} \\
Task & Balanced acc. [95\% CI] & Plain acc. [95\% CI] & $n$ & Pass \\
\midrule
Hammer block & 94.8 [90.1, 98.5]\textsuperscript{B} & 95.0 [90.8, 98.3]\textsuperscript{B} & 120 & Yes \\
Bread into skillet & 58.2 [48.8, 67.0]\textsuperscript{B} & 56.1 [47.2, 65.0]\textsuperscript{B} & 120 & Yes \\
Phone onto stand & 79.3 [72.0, 86.3]\textsuperscript{B} & 78.9 [71.4, 85.8]\textsuperscript{B} & 120 & Yes \\
Rank blocks & 100.0 [96.9, 100.0]\textsuperscript{W} & 100.0 [96.9, 100.0]\textsuperscript{W} & 120 & Yes \\
Cover blocks & 100.0 [96.9, 100.0]\textsuperscript{W} & 100.0 [96.9, 100.0]\textsuperscript{W} & 120 & Yes \\
Swap T-blocks & 100.0 [96.9, 100.0]\textsuperscript{W} & 100.0 [96.9, 100.0]\textsuperscript{W} & 120 & Yes \\
Clear circled & 100.0 [96.9, 100.0]\textsuperscript{W} & 100.0 [96.9, 100.0]\textsuperscript{W} & 120 & Yes \\
Open to fraction & 100.0 [96.9, 100.0]\textsuperscript{W} & 100.0 [96.9, 100.0]\textsuperscript{W} & 120 & Yes \\
Route around obstacle & 100.0 [96.9, 100.0]\textsuperscript{W} & 100.0 [96.9, 100.0]\textsuperscript{W} & 120 & Yes \\
\bottomrule
\end{tabular}\par\smallskip
\begin{tabular}{@{}lcccccc@{}}
\toprule
\multicolumn{7}{c}{(b) Covered evaluation episodes and joint language reference} \\
Task & $n_{\rm KF}$ & Pcov [95\% CI] & KF [95\% CI] & KF/J & L/J & U \\
\midrule
Hammer block & 56 & 95.2 [89.3, 100.0]\textsuperscript{B} & 100.0 [93.6, 100.0] & 51/51 & 50/51 & No \\
Bread into skillet & 53 & 62.9 [49.7, 75.5]\textsuperscript{B} & 98.1 [94.3, 100.0] & 45/46 & 30/46 & No \\
Phone onto stand & 49 & 78.2 [66.7, 89.1]\textsuperscript{B} & 95.9 [89.8, 100.0] & 40/41 & 34/41 & No \\
Rank blocks & 49 & 100.0 [92.7, 100.0]\textsuperscript{W} & 81.6 [71.4, 91.8] & 34/42 & 33/42 & Yes \\
Cover blocks & 57 & 100.0 [93.7, 100.0]\textsuperscript{W} & 100.0 [93.7, 100.0] & 52/52 & 52/52 & No \\
Swap T-blocks & 60 & 100.0 [94.0, 100.0]\textsuperscript{W} & 98.3 [95.0, 100.0] & 59/60 & 60/60 & No \\
Clear circled & 60 & 100.0 [94.0, 100.0]\textsuperscript{W} & 91.7 [85.0, 98.3] & 55/60 & 55/60 & No \\
Open to fraction & 47 & 100.0 [92.4, 100.0]\textsuperscript{W} & 87.2 [76.6, 95.7] & 27/32 & 27/32 & No \\
Route around obstacle & 60 & 100.0 [94.0, 100.0]\textsuperscript{W} & 100.0 [94.0, 100.0] & 60/60 & 60/60 & No \\
\bottomrule
\end{tabular}
\endgroup
   \caption{\textbf{Prediction from the \emph{+KF} encoder.} (a) Class-balanced and plain accuracy on the same full held-out set. Class-balanced accuracy determines the pass. (b) On the policy's covered evaluation episodes ($n_{\mathrm{KF}}$): Pcov, the predictor's plain accuracy; KF, the policy's answer accuracy; U, the pre-registered criterion for unused information (predictor lower bound above policy upper bound), a statistical screen rather than a causal conclusion. J: episodes covered by both \emph{+KF} and \emph{Language}; KF/J and L/J: correct counts of each model on J. Superscripts: W, Wilson interval, used only when an estimate is 0 or 1; B, bootstrap interval over seeds and episodes.}
  \label{tab:supp_probe_kf}
\end{table*}

\section{Per-task results of the eight policies}
\label{sec:supp_board}
\Cref{tab:supp_board} reports the per-task success counts of the eight policies summarized in \cref{tab:board}.
Each policy is trained on 150 demonstrations per task and evaluated on all 120 evaluation episodes per task, scored by task success; the diagnostic ablations (\cref{tab:main,tab:supp_pertask}) evaluate the 60-episode position-balanced subset (\cref{sec:supp_events}).
ACT executes whole chunks on C3 and single steps on C1 and C2, whereas X-VLA executes end-effector chunks on C2 and C3 and single steps on C1.
Both here and in \cref{tab:main}, \memzero is scored with its state normalization statistics loaded; here it uses the leaderboard checkpoints with the default anchor frozen at frame 0, whereas \cref{tab:main} evaluates separate checkpoints retrained on the three-task subset with the relocated gesture anchor (\cref{tab:supp_keyframes,tab:supp_policy_repro}).

\begin{table*}[t]
  \centering
  \footnotesize
  \setlength{\tabcolsep}{4pt}
  \begin{tabular}{@{}llccccccccc@{}}
    \toprule
    & Task & $n$ & \pizerofive & GR00T & \memzero & DM0 & ACT & Fast-WAM & GigaWorld & X-VLA \\
    \midrule
    C1 & Hammer block & 120 & 12 & 21 & 3 & 9 & 2 & 6 & 9 & 3 \\
    C1 & Hang mug & 120 & 14 & 0 & 1 & 0 & 4 & 3 & 1 & 0 \\
    C1 & Place A left of B & 120 & 34 & 7 & 4 & 9 & 3 & 3 & 5 & 5 \\
    C1 & Place A right of B & 120 & 26 & 5 & 5 & 4 & 3 & 6 & 4 & 12 \\
    C1 & Bread into skillet & 120 & 24 & 3 & 6 & 3 & 5 & 3 & 3 & 1 \\
    C1 & Mouse onto pad & 120 & 10 & 2 & 0 & 1 & 0 & 0 & 0 & 0 \\
    C1 & Object onto scale & 120 & 26 & 2 & 1 & 2 & 0 & 0 & 0 & 0 \\
    C1 & Object onto stand & 120 & 24 & 6 & 3 & 7 & 4 & 9 & 10 & 2 \\
    C1 & Phone onto stand & 120 & 30 & 5 & 5 & 11 & 2 & 4 & 8 & 0 \\
    \midrule
    C2 & Insert batteries & 120 & 28 & 0 & 12 & 0 & 0 & 0 & 0 & 0 \\
    C2 & Rank blocks & 120 & 6 & 0 & 4 & 0 & 0 & 0 & 0 & 0 \\
    C2 & Cover blocks & 120 & 13 & 14 & 18 & 9 & 0 & 15 & 0 & 0 \\
    C2 & Blocks to mat and back & 120 & 2 & 0 & 0 & 0 & 0 & 0 & 0 & 0 \\
    C2 & Press buttons & 120 & 24 & 0 & 0 & 0 & 0 & 0 & 0 & 0 \\
    C2 & Put back block & 120 & 6 & 1 & 0 & 8 & 0 & 0 & 0 & 0 \\
    C2 & Rearrange blocks & 120 & 1 & 0 & 1 & 0 & 0 & 0 & 0 & 0 \\
    C2 & Swap T-blocks & 120 & 25 & 0 & 20 & 1 & 1 & 0 & 0 & 0 \\
    C2 & Swap blocks & 120 & 36 & 0 & 14 & 0 & 0 & 8 & 0 & 0 \\
    \midrule
    C3 & Align object & 120 & 5 & 4 & 1 & 1 & 2 & 0 & 0 & 1 \\
    C3 & Bimanual gap & 120 & 19 & 5 & 7 & 3 & 4 & 0 & 0 & 0 \\
    C3 & Clear circled & 120 & 27 & 33 & 0 & 16 & 21 & 5 & 0 & 2 \\
    C3 & Hammer swing & 120 & 14 & 4 & 0 & 1 & 0 & 0 & 0 & 0 \\
    C3 & Open to fraction & 120 & 26 & 8 & 20 & 30 & 32 & 26 & 0 & 7 \\
    C3 & Rotate sign & 120 & 17 & 2 & 3 & 0 & 3 & 0 & 0 & 0 \\
    C3 & Stack by height & 120 & 20 & 1 & 9 & 0 & 5 & 3 & 0 & 0 \\
    C3 & Shake bottle & 120 & 15 & 21 & 23 & 14 & 0 & 7 & 4 & 0 \\
    C3 & Route around obstacle & 120 & 47 & 42 & 1 & 15 & 10 & 2 & 0 & 0 \\
    \bottomrule
  \end{tabular}
  \caption{\textbf{Eight policies across all 27 tasks: successful episodes per task.} $n$: evaluation episodes per task.}
  \label{tab:supp_board}
\end{table*}

\section{Decision events and answer detectors}
\label{sec:supp_events}
\Cref{tab:supp_events} lists the decision event for each diagnostic task.
An episode abstains if the event does not occur or the required state is missing.
Every event resolves the full answer, so the uniform reference is $1/|\mathcal{A}|$.

On \emph{Cover blocks}, success ends the episode at the step both grippers open, so the second lid may still touch a gripper, causing the original detector to abstain.
The revised rule also counts that lid as released if both grippers are open at the last step and the lid has stayed on the block for the last 20\,ms; it reads no success state.
We added this rule after seeing standard-input results on this task and \emph{+KF} results on other tasks, before any \emph{Language} or \emph{+KF} result on \emph{Cover blocks} (\cref{tab:supp_cover}).

On \emph{Rank blocks}, 10 of the 60 evaluation episodes start with the blocks already in the gestured order (one in six, as the balanced answers imply); there a policy that only presses the confirm button is scored correct.
Across all 120 evaluation episodes, the best rule that always takes the same rank (left to right, front to back, or by distance) scores 41.7, 42.5, and 41.7\% on C1 and 21.7\% on \emph{Rank blocks}; on the selected 60, each of these rules scores exactly $1/|\mathcal{A}|$.
We fixed this subset from scenes and answers alone after 20 episodes of one evaluation had run, and discarded those episodes.
Among rules the selection does not balance, the best scores 40.0\% (24 of 60 episodes; rank by distance to the left arm on \emph{Bread into skillet}, chance 33.3\%).
Because other rules are not balanced, we evaluate gesture use against the standard input on the same episodes.

Expert replays of 64 evaluation scenes (two per answer on each task) all returned the executed answer, and no replay matched any other answer label (0 of 200 comparisons); these comparisons reuse each replay's trajectory rather than executing the other answers in the same scene.

\begin{table*}[h]
  \centering
  \small
  \begin{tabular}{@{}lp{11.5cm}c@{}}
    \toprule
    Task & Decision event and detector output & Chance (\%) \\
    \midrule
    Hammer block & First hammer copy held by a gripper and lifted over 2.5\,cm; slot & 33.3 \\
    Bread into skillet & First roll held by a gripper and lifted over 2.5\,cm; slot & 33.3 \\
    Phone onto stand & First phone copy held by a gripper and lifted over 2.5\,cm; slot & 33.3 \\
    Rank blocks & Order of the three blocks at the first press of the confirm button, or at the end of the episode if a block was carried; full order & 16.7 \\
    Cover blocks & First two lids released onto target blocks; ordered pairs & 16.7 \\
    Swap T-blocks & First T-block moved over 8\,cm, back on the table and released; direction & 33.3 \\
    Clear circled & Candidates lifted over 2.5\,cm during the episode; selected set & 25.0 \\
    Open to fraction & Door opening after it settles, assigned to the nearer of 0.45 and 0.70; fraction & 50.0 \\
    Route around obstacle & Side of the obstacle on which the box first crosses its center plane; route & 50.0 \\
    \bottomrule
  \end{tabular}
  \caption{\textbf{Decision events on the diagnostic subset.} Detector output and chance answer accuracy per task.}
  \label{tab:supp_events}
\end{table*}

\begin{table*}[t]
  \centering
  \footnotesize\setlength{\tabcolsep}{4pt}
\begin{tabular}{@{}lccccccc@{}}
\toprule
Input & Frozen correct/covered & Revised correct/covered & Frozen succ./n & Revised succ./n & Added & Added successful & Added correct \\
\midrule
Standard & 0/47 & 6/53 & 6/60 & 6/60 & 6 & 6 & 6 \\
\emph{+KF} & 0/0 & 57/57 & 57/60 & 57/60 & 57 & 57 & 57 \\
Language & 0/0 & 54/54 & 54/60 & 54/60 & 54 & 54 & 54 \\
\bottomrule
\end{tabular}
  \caption{\textbf{\emph{Cover blocks} under the original and revised detectors.} Added: episodes where the original detector abstains and the revised one decides. Every added detection occurs in an episode confirmed by the simulator's success check and equals the gestured answer. With the original detector, \emph{+KF} minus Standard and \emph{Language} minus Standard are reliably positive on eight of nine tasks, and reading (3) applies to five tasks. With the standard input, 31 of 53 covered episodes on \emph{Cover blocks} go to one of the six pairings, so its choices are not uniform. Without \emph{Cover blocks}, task-macro answer accuracy is 32.7\%, 94.1\%, and 87.9\% for the standard, \emph{+KF}, and \emph{Language} models.}
  \label{tab:supp_cover}
\end{table*}

\begin{table}[h]
  \centering
  \scriptsize
  \begin{tabular}{@{}lcccc@{}}
\toprule
Task & Standard & Hand-free & \emph{+KF} & Language \\
\midrule
Hammer block & 18 / 25 & -- & 3 / 4 & 4 / 6 \\
Bread into skillet & 12 / 12 & 18 / 18 & 7 / 7 & 10 / 10 \\
Phone onto stand & 7 / 12 & -- & 5 / 11 & 4 / 12 \\
Rank blocks & 17 / 25 & 22 / 33 & 7 / 11 & 8 / 14 \\
Cover blocks & 7 / 7 & -- & 3 / 3 & 6 / 6 \\
Swap T-blocks & 0 & -- & 0 & 0 \\
Clear circled & 0 & -- & 0 & 0 \\
Open to fraction & 5 / 15 & 13 / 19 & 9 / 13 & 12 / 22 \\
Route around obstacle & 1 / 1 & -- & 0 & 0 \\
\midrule
All & 67 / 97 & 53 / 70 & 34 / 49 & 44 / 70 \\
\bottomrule
\end{tabular}
   \caption{\textbf{What \pizerofive does when no answer is detected.} Each cell shows uncovered episodes in which a task object moves by at least 2\,cm, over all uncovered episodes of 60. In the remaining uncovered episodes, a gripper touches a task object without moving it; no uncovered episode lacks such contact. Task objects exclude distractors and look-alike clones; on \emph{Open to fraction} a change of at least 0.05 in door opening, and on \emph{Rank blocks} a press of the confirm button, also count as movement. Counted post hoc from the per-step records, as a description only. Counting displacement alone, the moved episodes are 62, 40, 25, and 32 for the standard, hand-free, \emph{+KF}, and \emph{Language} models. Six uncovered episodes are successes missed by the detector (standard: one on \emph{Phone onto stand}; \emph{+KF}: one each on \emph{Bread into skillet} and \emph{Phone onto stand}; \emph{Language}: two on \emph{Open to fraction}, one on \emph{Phone onto stand}); these are the only uncovered episodes that end before the step limit. A detected answer falls outside the answer set only on \emph{Clear circled} (7 of 60 standard-input and 1 of 60 \emph{+KF} episodes), where the policy lifts a set that no answer contains.}
  \label{tab:supp_uncovered}
\end{table}

\begin{figure}[h]
  \centering
  \includegraphics[width=\linewidth]{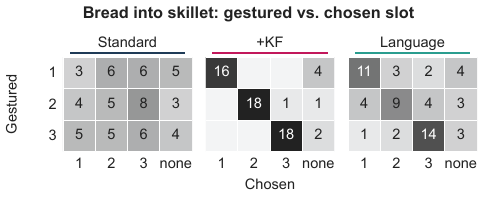}%
  \caption{\textbf{Gestured versus chosen slot on \emph{Bread into skillet}}, 60 episodes per input; none: no answer detected; blank cells are zero. With the standard input, each gestured row spreads across all slots; with \emph{+KF}, nearly all detected choices lie on the diagonal.}
  \label{fig:supp_confusion}
\end{figure}

\section{Gesture keyframes (+KF) and the Mem-0 anchor}

\Cref{tab:supp_keyframes} lists the head-camera keyframes cached by \emph{+KF} and the frame used by each relocated \memzero anchor.
Three post hoc checks follow: shifting all three keyframes by 8 frames (\cref{tab:supp_kfshift}), re-rendering the gesture for another answer (\cref{tab:supp_kfswap}), and retraining with evenly spaced keyframes (\cref{tab:supp_kfu}).

\begin{table}[h]
  \centering
  \small
  \begin{tabular}{@{}llcc@{}}
\toprule
Cat. & Task & \emph{+KF} frames & Mem-0 anchor \\
\midrule
C1 & Hammer block & 48, 66, 130 & 65 \\
C1 & Bread into skillet & 48, 66, 130 & 65 \\
C1 & Phone onto stand & 48, 66, 130 & 65 \\
C2 & Rank blocks & 65, 115, 165 & 65 \\
C2 & Cover blocks & 65, 115, 180 & 65 \\
C2 & Swap T-blocks & 48, 65, 85 & 85 \\
C3 & Clear circled & 79, 106, 133 & 170 \\
C3 & Open to fraction & 58, 95, 140 & 140 \\
C3 & Route around obstacle & 78, 104, 131 & 170 \\
\bottomrule
\end{tabular}
   \caption{\textbf{Frame indices.} Zero-based indices into the head-camera stream of the instruction phase, fixed per task and identical across answers. Frames fall on gesture holds or are spread over a moving gesture. The hand-free control repeats frame 0; \memzero is trained and evaluated on the three-task subset (\emph{Bread into skillet}, \emph{Rank blocks}, and \emph{Open to fraction}), with the remaining anchor indices recorded from the shared configuration.}
  \label{tab:supp_keyframes}
\end{table}

\begin{table*}[t]
  \centering
  \small
  \begin{tabular}{@{}llcc@{}}
\toprule
Cat. & Task & Answer acc.\ ($-8$ / 0 / $+8$) & Success ($-8$ / 0 / $+8$) \\
\midrule
C1 & Hammer block & 100.0 / 100.0 / 100.0 & 63.3 / 71.7 / 71.7 \\
C1 & Bread into skillet & 96.2 / 98.1 / 96.2 & 61.7 / 63.3 / 70.0 \\
C1 & Phone onto stand & 93.5 / 95.9 / 95.8 & 46.7 / 61.7 / 61.7 \\
C2 & Rank blocks & 86.4 / 81.6 / 81.4 & 35.0 / 50.0 / 35.0 \\
C2 & Cover blocks & 100.0 / 100.0 / 100.0 & 95.0 / 95.0 / 100.0 \\
C2 & Swap T-blocks & 98.3 / 98.3 / 98.3 & 93.3 / 91.7 / 95.0 \\
C3 & Clear circled & 84.7 / 91.7 / 90.0 & 66.7 / 75.0 / 76.7 \\
C3 & Open to fraction & 89.4 / 87.2 / 88.6 & 61.7 / 53.3 / 51.7 \\
C3 & Route around obstacle & 100.0 / 100.0 / 100.0 & 86.7 / 76.7 / 80.0 \\
\midrule
\multicolumn{2}{@{}l}{Macro over nine tasks} & 94.3 / 94.8 / 94.5 & 67.8 / 70.9 / 71.3 \\
\bottomrule
\end{tabular}
   \caption{\textbf{Keyframe timing check (post hoc).} The same trained \emph{+KF} models evaluated with all three keyframes shifted 8 frames earlier ($-8$) or later ($+8$), on the same 60 episodes per task. Answer accuracy is over covered episodes; success is over all 60. On episodes covered under both timings, the task-macro change in answer accuracy is $+0.4$ ($[-1.2, 2.0]$) and $+0.3$ ($[-1.1, 1.8]$) points; across all evaluation episodes, the task-macro change in success is $-3.1$ ($[-6.5, 0.0]$) and $+0.4$ ($[-3.0, 3.7]$) points.}
  \label{tab:supp_kfshift}
\end{table*}

\begin{table*}[t]
  \centering
  \small
\begingroup\scriptsize\setlength{\tabcolsep}{3pt}
\begin{tabular}{@{}lcccccccc@{}}
\toprule
Task & Follow $b$ & Keep $a$ & Other & Abstain & Success ($b$) & Orig.\ \emph{+KF} & Chance & $\Delta$ [95\% CI] \\
\midrule
Hammer block & 95.0 & 0.0 & 0.0 & 5.0 & 73.3 & 93.3 & 33.3 & +1.7 [-5.0, 8.3] \\
Bread into skillet & 93.3 & 0.0 & 0.0 & 6.7 & 68.3 & 86.7 & 33.3 & +6.7 [-3.3, 16.7] \\
Phone onto stand & 85.0 & 0.0 & 5.0 & 10.0 & 60.0 & 78.3 & 33.3 & +6.7 [-5.0, 18.3] \\
Rank blocks & 58.3 & 5.0 & 1.7 & 35.0 & 31.7 & 66.7 & 16.7 & -8.3 [-26.7, 10.0] \\
Cover blocks & 95.0 & 1.7 & 0.0 & 3.3 & 95.0 & 95.0 & 16.7 & +0.0 [-6.7, 8.3] \\
Swap T-blocks & 98.3 & 0.0 & 0.0 & 1.7 & 96.7 & 98.3 & 33.3 & +0.0 [-5.0, 5.0] \\
Clear circled & 95.0 & 0.0 & 5.0 & 0.0 & 75.0 & 91.7 & 25.0 & +3.3 [-5.0, 11.7] \\
Open to fraction & 60.0 & 18.3 & 0.0 & 21.7 & 48.3 & 68.3 & 50.0 & -8.3 [-25.0, 8.3] \\
Route around obstacle & 100.0 & 0.0 & 0.0 & 0.0 & 85.0 & 100.0 & 50.0 & +0.0 [0.0, 0.0] \\
\midrule
Task macro & 86.7 & 2.8 & 1.3 & 9.3 & 70.4 & 86.5 & 32.4 & +0.2 [-3.5, 3.9] \\
\bottomrule
\end{tabular}
\endgroup
   \caption{\textbf{Answer-swap check (post hoc).} The same trained \emph{+KF} models on the same 60 episodes per task, with the gesture re-rendered for another answer $b$, the next answer after the original $a$ in a fixed order; object layout, hand, instruction, and keyframe indices are unchanged, and all 540 swapped gestures were generated without fallback. Follow $b$, Keep $a$, Other, Abstain, and Success ($b$, scored against $b$) are percentages of all 60 episodes; Orig.\ \emph{+KF} is the correct-choice rate with the original gesture on the same episodes, and $\Delta$ is Follow $b$ minus Orig.\ \emph{+KF} in points, with a paired answer-stratified bootstrap interval. The Wilson lower bound of Follow $b$ is above chance on all tasks but \emph{Open to fraction} (47.4\% against 50\%); the Wilson upper bound of Keep $a$ is below chance on every task. In 413 of the 540 episode pairs, the original \emph{+KF} model chose $a$ and the same model chooses $b$ after the swap. On \emph{Cover blocks}, 57 of the 60 swapped-episode decisions come from the post hoc detector rule, so Follow $b$ there coincides with success.}
  \label{tab:supp_kfswap}
\end{table*}

\begin{table*}[t]
  \centering
  \small

\begingroup\scriptsize\setlength{\tabcolsep}{3pt}
\resizebox{\linewidth}{!}{%
\begin{tabular}{@{}llccccccccc@{}}
\toprule
 & & \multicolumn{4}{c}{Answer accuracy (\%)} & \multicolumn{4}{c}{Success (\%)} & Correct choice \\
\cmidrule(lr){3-6}\cmidrule(lr){7-10}
Task & Even frames & Standard & Hand-free & \emph{+KF} & Even & Standard & Hand-free & \emph{+KF} & Even & Even $-$ \emph{+KF} [95\% CI] \\
\midrule
Bread into skillet & 48/96/144 & 29.2 & 35.7 & 98.1 & 96.2 & 18.3 & 15.0 & 63.3 & 66.7 & -1.7 [-8.3, 5.0] \\
Rank blocks & 57/114/170 & 5.7 & 18.5 & 81.6 & 77.3 & 3.3 & 5.0 & 50.0 & 33.3 & -10.0 [-21.7, 1.7] \\
Open to fraction & 53/106/159 & 46.7 & 36.6 & 87.2 & 79.2 & 18.3 & 10.0 & 53.3 & 46.7 & -5.0 [-18.3, 8.3] \\
\midrule
Three-task macro & -- & 27.2 & 30.3 & 89.0 & 84.2 & 13.3 & 10.0 & 55.6 & 48.9 & -5.6 [-12.2, 0.6] \\
\bottomrule
\end{tabular}%
}
\endgroup
   \caption{\textbf{Evenly spaced keyframes (post hoc).} \pizerofive retrained on the three-task subset with the three extra head-camera frames at one quarter, one half, and three quarters of the instruction phase (Even), fixed before training; the other columns repeat the per-task results on the same 60 episodes. Answer accuracy is over covered episodes and success over all 60; the last column is the paired difference in correct-choice rate with an answer-stratified bootstrap interval. In answer accuracy on jointly covered episodes, \emph{Even} is reliably above the standard input and the hand-free control on all three tasks and differs from \emph{+KF} by $-2.4$ points [$-7.3$, 2.4] (three-task macro). Frame offsets from \emph{+KF}: 0/+30/+14 on \emph{Bread into skillet}, $-8$/$-1$/+5 on \emph{Rank blocks}, and $-5$/+11/+19 on \emph{Open to fraction}. The quarter points divide the instruction phase of the training demonstrations, measured from its first frame to the first change in the action: 192, 227, and 212 frames, two more than the scheduled lengths in \cref{tab:supp_tasks}.}
  \label{tab:supp_kfu}
\end{table*}

\section{Gesture-timing randomization (post hoc)}
\label{sec:supp_kfjit}
In \bench, the instruction-phase timeline is fixed per task, so the \emph{+KF} keyframe indices and \emph{Even} quarter points never encounter a gesture that starts earlier or later than in training.
This check was added after the main and swap results, with its readings fixed before any randomized episode was run; it tests whether the gains of \cref{sec:intervention} depend on that fixed timeline.
In the same 60 evaluation scenes per task, we insert $N$ hand-free still frames before the hand enters, with $N$ drawn uniformly from 0 to 90 by a hash of the task and scene seed that does not use the answer; the gesture frames, hand, instruction, and scene are unchanged.
We evaluate the existing trained models without retraining.
Four frame rules read the three extra frames: \emph{Fixed}, the \emph{+KF} indices of \cref{tab:supp_keyframes}; \emph{Entry}, those indices shifted by $t_e - e_{\mathrm{ref}}$, where $t_e$ is the first head-camera frame whose pixel difference from the first instruction-phase frame marks the hand (at least 64 pixels with a maximum channel difference above 32) and $e_{\mathrm{ref}}$ is the low median of the entry frames detected on the task's training demonstrations; \emph{Length}, the \emph{Even} quarters of the actual instruction-phase length; and \emph{Visible}, the quarters of the detected hand-visible interval.
Neither \emph{Entry} nor \emph{Visible} reads $N$.
Across tasks, the detected entry frame deviates from $e_{\mathrm{ref}} + N$ by $-14$ to $+10$ frames, with per-task standard deviations between 1.0 and 5.5 frames.

\Cref{tab:supp_kfjit} lists the per-task results.
The prespecified reading uses the paired difference in task-macro correct-choice rate between the randomized and unrandomized evaluations of the same model (answer-stratified bootstrap, 95\% interval): an interval entirely below zero reads as a decrease, and an interval within $[-10, 10]$ points reads as within the 10-point margin.
\emph{Fixed}: $-33.5$ [$-37.8$, $-29.3$] over the nine tasks, a decrease on every task.
\emph{Entry}: $-1.3$ [$-3.3$, $0.7$], within the margin.
\emph{Length}: $-22.8$ [$-30.0$, $-15.6$] over the three tasks, a decrease.
\emph{Visible}: $-7.2$ [$-13.3$, $-1.1$], a decrease whose interval extends beyond $-10$ points; because the inserted copies of frame 0 shift the detected hand-visible interval by $+N$, \emph{Visible} selects the same three images for every $N \ge 0$, so this difference from \texttt{Unrand.}\ (\emph{Length}) reflects switching from \emph{Length} to \emph{Visible} quarters without retraining rather than sensitivity to $N$.
Shifting all \emph{+KF} keyframes 8 frames earlier or later without randomizing the timeline (\cref{tab:supp_kfshift}) changes task-macro answer accuracy by at most 0.5 points.

\begin{table}[t]
  \centering
\begingroup\scriptsize\setlength{\tabcolsep}{4pt}
\resizebox{\linewidth}{!}{%
\begin{tabular}{@{}lcccccc@{}}
\toprule
\multicolumn{7}{@{}l}{\emph{+KF} model (nine tasks)} \\
 & \multicolumn{3}{c}{Correct choice (\%)} & \multicolumn{3}{c}{Success (\%)} \\
\cmidrule(lr){2-4}\cmidrule(lr){5-7}
Task & Unrand. & Fixed & Entry & Unrand. & Fixed & Entry \\
\midrule
Hammer block & 93.3 & 66.7 & 93.3 & 71.7 & 36.7 & 61.7 \\
Bread into skillet & 86.7 & 51.7 & 83.3 & 63.3 & 38.3 & 61.7 \\
Phone onto stand & 78.3 & 56.7 & 75.0 & 61.7 & 35.0 & 55.0 \\
Rank blocks & 66.7 & 28.3 & 66.7 & 50.0 & 18.3 & 45.0 \\
Cover blocks & 95.0 & 41.7 & 96.7 & 95.0 & 41.7 & 96.7 \\
Swap T-blocks & 98.3 & 68.3 & 98.3 & 91.7 & 60.0 & 91.7 \\
Clear circled & 91.7 & 66.7 & 85.0 & 75.0 & 55.0 & 78.3 \\
Open to fraction & 68.3 & 45.0 & 68.3 & 53.3 & 30.0 & 56.7 \\
Route around obstacle & 100.0 & 51.7 & 100.0 & 76.7 & 41.7 & 76.7 \\
\midrule
Task macro & 86.5 & 53.0 & 85.2 & 70.9 & 39.6 & 69.3 \\
\midrule
\multicolumn{7}{@{}l}{\emph{Even} model (three tasks)} \\
 & \multicolumn{3}{c}{Correct choice (\%)} & \multicolumn{3}{c}{Success (\%)} \\
\cmidrule(lr){2-4}\cmidrule(lr){5-7}
Task & Unrand. & Length & Visible & Unrand. & Length & Visible \\
\midrule
Bread into skillet & 85.0 & 66.7 & 83.3 & 66.7 & 53.3 & 66.7 \\
Rank blocks & 56.7 & 31.7 & 56.7 & 33.3 & 26.7 & 35.0 \\
Open to fraction & 63.3 & 38.3 & 43.3 & 46.7 & 26.7 & 35.0 \\
\midrule
Task macro & 68.3 & 45.6 & 61.1 & 48.9 & 35.6 & 45.6 \\
\bottomrule
\end{tabular}%
}
\endgroup
  \caption{\textbf{Gesture-timing randomization (post hoc).} Correct-choice rate and success over all 60 episodes per task for the same trained \emph{+KF} models (nine tasks) and \emph{Even} models (three tasks), evaluated on the unrandomized timeline under their training rule (Unrand.: \emph{Fixed} for \emph{+KF}, \emph{Length} for \emph{Even}) and with 0 to 90 hand-free frames inserted before the hand enters. Fixed: training-time keyframe indices. Entry: indices shifted by the detected hand-entry frame. Length: \emph{Even} quarters of the actual instruction-phase length. Visible: quarters of the detected hand-visible interval. Intervals and paired differences are in the analysis record.}
  \label{tab:supp_kfjit}
\end{table}

\section{Retraining with randomized gesture onset}
\label{sec:supp_kfmem}
The randomization of \cref{sec:supp_kfjit} evaluates models trained on the fixed timeline.
Here, we retrain \emph{Even} on the three-task subset with the gesture delayed in every training demonstration, so the training data include the timing variation applied at evaluation.
For demonstration $i$ of a task, the delay $N_i$ is the SHA-256 hash of the string ``train:\emph{task}:$i$'' modulo 91; evaluation delays hash ``\emph{task}:\emph{seed}'' (\cref{sec:supp_kfjit}), so the two come from separate hashes.
Two frame rules select the three extra frames.
The time-keyed rule takes the \emph{Length} quarters of the delayed instruction phase, of length $L+N_i$ for the task's instruction-phase length $L$; a quarter point inside the delay maps to the first instruction-phase frame, which the inserted frames repeat, and any later point maps back by $N_i$ frames.
The hand-keyed rule takes the \emph{Visible} quarters of the hand-visible interval found by the detector of \cref{sec:supp_kfjit} within the instruction phase; the inserted frames are hand-free, so the interval and its quarter points shift by exactly $N_i$ and the selected frames do not depend on $N_i$.
The first time-keyed frame falls inside the delay in 21\% of the training demonstrations, and every demonstration keeps at least two of its three time-keyed frames inside the hand-visible interval.
In the randomized evaluation, the time-keyed rule keeps two of its three frames inside the hand-visible interval in 103 of the 180 episodes and all three in the other 77; the hand-keyed rule keeps all three in every episode.
Both models use the \emph{Even} recipe and differ from it only in the three frames stored with each demonstration.
We evaluate each model under its own frame rule on the 60 scenes per task of \cref{tab:supp_kfjit}, once on the unrandomized timeline and once with the delays of \cref{sec:supp_kfjit}.
With the prespecified paired difference in task-macro correct-choice rate, the time-keyed model changes by $-3.9$ [$-10.0$, 2.2] points under randomized timing, within the 10-point margin.
Compared with \emph{Even} trained on the fixed timeline under the same \emph{Length} rule (\cref{tab:supp_kfu,tab:supp_kfjit}), it scores 16.7 [7.8, 25.0] points higher under randomized timing and differs by $-2.2$ [$-9.4$, 5.0] points on the unrandomized timeline, so training on varied timing removes most of the loss from time-keyed frames.
The hand-keyed model changes by 0.0: the delay shifts the detected interval by $N$, so the three stored images are identical, and all 180 episodes repeat their unrandomized answer, success, and episode length.
Under randomized timing, the hand-keyed model minus the time-keyed model is 12.2 [3.9, 21.1] points; 8.3 [0.6, 16.1] of this difference is already present on the unrandomized timeline, mostly on \emph{Rank blocks} (18.3 [5.0, 31.7]).
In success, the difference under randomized timing is 6.7 [$-1.7$, 15.6] points.

\begin{table*}[t]
  \centering
\begingroup\footnotesize\setlength{\tabcolsep}{5pt}
\begin{tabular}{@{}lcccccccc@{}}
\toprule
 & \multicolumn{4}{c}{Correct choice (\%)} & \multicolumn{4}{c}{Success (\%)} \\
\cmidrule(lr){2-5}\cmidrule(lr){6-9}
 & \multicolumn{2}{c}{Time-keyed} & \multicolumn{2}{c}{Hand-keyed} & \multicolumn{2}{c}{Time-keyed} & \multicolumn{2}{c}{Hand-keyed} \\
\cmidrule(lr){2-3}\cmidrule(lr){4-5}\cmidrule(lr){6-7}\cmidrule(lr){8-9}
Task & Unrand. & Rand. & Unrand. & Rand. & Unrand. & Rand. & Unrand. & Rand. \\
\midrule
Bread into skillet & 85.0 & 81.7 & 88.3 & 88.3 & 68.3 & 61.7 & 70.0 & 70.0 \\
Rank blocks & 55.0 & 51.7 & 73.3 & 73.3 & 36.7 & 35.0 & 38.3 & 38.3 \\
Open to fraction & 58.3 & 53.3 & 61.7 & 61.7 & 43.3 & 36.7 & 45.0 & 45.0 \\
\midrule
Task macro & 66.1 & 62.2 & 74.4 & 74.4 & 49.4 & 44.4 & 51.1 & 51.1 \\
\bottomrule
\end{tabular}
\endgroup
  \caption{\textbf{\emph{Even} retrained with randomized gesture onset.} Correct-choice rate and success over all 60 episodes per task, on the unrandomized timeline (Unrand.) and with 0 to 90 hand-free frames inserted before the hand enters (Rand.). Time-keyed: \emph{Length} quarters of the delayed instruction phase. Hand-keyed: \emph{Visible} quarters of the detected hand-visible interval. Intervals and paired differences are in the analysis record.}
  \label{tab:supp_kfmem}
\end{table*}

\section{Observation-window audit}
A static audit of XPolicyLab at commit \texttt{\suppAuditCommit} covers the \suppAuditCount\ non-demo adapters (those with a \texttt{model.py} under \texttt{policy/}): \suppAuditCurrent\ send only the most recent observation to the model at prediction time. The audit inspects code only, without loading checkpoints, so caches inside third-party networks are outside its scope. \Cref{tab:supp_adapters} lists the observation inputs and code references.

\begin{table*}[t]
  \centering
  {\renewcommand{\arraystretch}{0.85}
\begingroup\scriptsize\setlength{\tabcolsep}{3pt}
\begin{tabular}{@{}p{.18\linewidth}p{.29\linewidth}p{.50\linewidth}@{}}
\toprule
Adapter & Observation input at prediction & Code reference \\
\midrule
A1 & Current only & \path{A1/model.py:406,409,421} \\
ACT & Current only & \path{ACT/detr/act_policy.py:173,174}; \path{ACT/model.py:37} \\
AHA\_WAM & Current input; execution history depends on checkpoint & \path{AHA_WAM/model.py:457,478,521,531,535} \\
Abot\_M0 & Current only & \path{Abot_M0/model.py:345,348,355} \\
Being\_H05 & Current only & \path{Being_H05/model.py:106,109,115} \\
DP & Latest 3 observations & \path{DP/diffusion_policy/env_runner/dp_runner.py:30,57}; \path{DP/model.py:102}; \path{DP/diffusion_policy/config/robot_dp.yaml:14} \\
Dexbotic\_DM0 & Current only & \path{Dexbotic_DM0/model.py:168,171,185} \\
Dexora\_1B & Configured image history; default 1 & \path{Dexora_1B/model.py:151,371,372,388,442} \\
DreamZero & Latest 4 video frames & \path{DreamZero/model.py:221,255,293} \\
EventVLA & Current input; execution anchors and event memory & \path{EventVLA/model.py:334,356,357,432,439} \\
FastWAM & Current only & \path{FastWAM/model.py:128,132,160} \\
G05 & Current input; prediction history depends on processor & \path{G05/model.py:220,225,273,299,346} \\
GO1 & Current only & \path{GO1/model.py:205,208,217} \\
GR00T\_N17 & Current only & \path{GR00T_N17/model.py:348,351,355} \\
GalaxeaVLA & Current only & \path{GalaxeaVLA/model.py:225,228,285} \\
GigaWorldPolicy & Current only & \path{GigaWorldPolicy/model.py:374,377,390} \\
H\_RDT & Current only & \path{H_RDT/model.py:317,348,363} \\
Hy\_Embodied\_05\_VLA & Video enabled: 6 frames; chunk cadence & \path{Hy_Embodied_05_VLA/model.py:247,248,259,395,401,444,569} \\
InternVLA\_A1 & 2 frames: current and 15 updates earlier & \path{InternVLA_A1/model.py:243,306,315,321,395} \\
InternVLA\_A1\_5 & Current only & \path{InternVLA_A1_5/model.py:365,368,444} \\
LDA\_1B & Current only & \path{LDA_1B/model.py:529,533,632} \\
LingBot\_VA & Execution KV/VAE cache and initial frame; mode dependent & \path{LingBot_VA/model.py:387,388,389,407,415} \\
LingBot\_VLA & Current only & \path{LingBot_VLA/model.py:481,484,491} \\
Mem\_0 & 30 feature slots + 1 anchor; fused features & \path{Mem_0/Mem_0/source/agent/memorymatters_agent.py:233,259,289}; \path{Mem_0/deploy.yml:48} \\
MolmoACT2 & Current only & \path{MolmoACT2/model.py:307,310,362} \\
OpenVLA\_OFT & Current only & \path{OpenVLA_OFT/model.py:417,420,440} \\
Pi\_0 & Current only & \path{Pi_0/model.py:114,117,124} \\
Pi\_05 & Current only & \path{Pi_05/model.py:125,128,144} \\
Pi\_0\_Fast & Current only & \path{Pi_0_Fast/model.py:114,117,124} \\
RDT\_1B & 2 image times; current state & \path{RDT_1B/model.py:369,370,387,406,407,408,409,410,411,414,418} \\
RISE & Current only & \path{RISE/model.py:73,76,81} \\
SmolVLA & Current only & \path{SmolVLA/model.py:324,327,395} \\
Spatial\_Forcing & Current only & \path{Spatial_Forcing/model.py:122,125,132} \\
Spirit\_v15 & Current only & \path{Spirit_v15/model.py:456,459,463} \\
TinyVLA & Current only & \path{TinyVLA/model.py:44,47,54} \\
X\_VLA & Current only & \path{X_VLA/model.py:412,415,448} \\
X\_WAM & Current only & \path{X_WAM/model.py:260,263,275} \\
Xiaomi\_Robotics\_0 & Current only & \path{Xiaomi_Robotics_0/model.py:454,457,461} \\
Xiaomi\_Robotics\_1 & Current only & \path{Xiaomi_Robotics_1/model.py:614,617,620} \\
starVLA & Current only & \path{starVLA/model.py:195,198,236} \\
\bottomrule
\end{tabular}
\endgroup
 }
  \caption{\textbf{Observation-window audit.} Paths and line numbers follow the archived audit at commit \texttt{\suppAuditCommit} and are relative to \texttt{XPolicyLab/policy/}. ``Current only'' denotes the latest update from each camera, not a single camera. Execution history is accumulated during action prediction and need not retain the instruction phase. Configured or unaudited spans remain unresolved; feature slots are not raw video frames.}
  \label{tab:supp_adapters}
\end{table*}

\section{Policy reproducibility table}
\label{sec:supp_repro}
\Cref{tab:supp_policy_repro,tab:supp_other_policies} record the local recipe and adapter settings across the benchmarked policies.
On NVIDIA H20 GPUs, a model trains in about 30 to 58 GPU-hours and a 60-episode evaluation takes about 8.
Relative to the XPolicyLab simulation recipe, we change the global \pizerofive batch size from \suppPiOfficialBatch\ to \suppPiBatch.
We use task-specific normalization, the torchcodec video decoder, and \suppPiWorkers\ data workers; the cosine decay schedule still spans \suppPiDecay\ updates although training stops at \suppPolicySteps.
The frame conditions pass the three cached head-camera frames (\cref{tab:supp_keyframes}) as additional $224 \times 224$ image slots (\texttt{extra\_0..2\_rgb}) alongside the three live cameras, without altering the vision tower or attention mask.
For Mem-0, we train the execution module and keep updating its anchor until the task-specific frame in \cref{tab:supp_keyframes}, instead of freezing the first frame; the compatibility patch defaults to frame \suppMemAnchorZero.

\begin{table*}[t]
  \centering
\begingroup\scriptsize\setlength{\tabcolsep}{3pt}
\begin{tabular}{@{}p{.20\linewidth}p{.36\linewidth}p{.40\linewidth}@{}}
\toprule
Item & $\pi_{0.5}$ & Mem-0 \\
\midrule
Audited XPolicyLab & \texttt{85ff90d} & \texttt{85ff90d} \\
Initialization & \texttt{pi05\_base} & \texttt{Qwen3-VL-2B-Instruct}; execution module \\
Evaluation checkpoint & \path{9999/params} & \path{final_step10000.pt} \\
Training updates & 10,000 & 10,000 \\
Batch & 64 global & 56 per GPU $\times$ 8 GPUs = 448 (training logs) \\
Learning rate & Cosine, peak $2.5\!\times\!10^{-5}$; decay 30,000 updates & Qwen $1\!\times\!10^{-5}$; action/classifier $1\!\times\!10^{-4}$; cosine \\
Observation history & Current observation & 30 feature slots + 1 anchor \\
Action horizon & 50; entire chunk executed & 30; entire chunk executed \\
Camera input & 3: head and both wrists & Head only (cam\_head) \\
Image size & Source $320\!\times\!240$; encoder $224\!\times\!224$ & Source $320\!\times\!240$; resized to $224\!\times\!224$ \\
State / action dims. & 14 robot; padded to 32 & 14 robot; embedded in 16 \\
Other inputs & Robot state and text; fixed frames for frame conditions & Robot state and text \\
\bottomrule
\end{tabular}
\endgroup
   \caption{\textbf{Policy reproducibility.} The commit identifies the audited upstream adapter base; project patches and launchers define the benchmark recipe. Checkpoint suffixes are relative to each task's run directory. The source dimensions describe recorded images; the encoder receives resized inputs. Mem-0 reads only the head view; its batch is the setting recorded in its training logs.}
  \label{tab:supp_policy_repro}
  \par\smallskip
  \begin{minipage}{\linewidth}\scriptsize
Sources (repository paths; P and M denote \path{Pi_05/} and \path{Mem_0/} under the audited \path{XPolicyLab/policy/}; the last four are in the benchmark code): \path{P/model.py:117}; \path{P/openpi/src/openpi/models/pi0_config.py:26}; \path{P/openpi/src/openpi/training/optimizer.py:16}; \path{M/model.py:225}; \path{M/deploy.yml:25}; \path{M/Mem_0/source/config/execution_module_train.yaml:62}; \path{M/train.sh:80}; \path{patches/xpolicylab/gesto_pi05_mem0.patch:567}; \path{patches/xpolicylab/gesto_pi05_mem0.patch:620}; \path{scripts/train/run_c123_pi05.sh:28}; \path{scripts/eval/run_gesture_eval_xpolicylab.sh:147}.
   \end{minipage}
\end{table*}

As recorded in their training logs, the three \memzero models were trained on eight GPUs with 56 samples per GPU and no gradient accumulation, giving an effective batch size of 448.

\begin{table*}[t]
  \centering
  \scriptsize
  \setlength{\tabcolsep}{4pt}
  \begin{tabular}{@{}p{.10\linewidth}p{.24\linewidth}p{.12\linewidth}p{.10\linewidth}p{.09\linewidth}p{.25\linewidth}@{}}
    \toprule
    \raggedright Policy & \raggedright Initialization & \raggedright Training budget & \raggedright Batch size & \raggedright Cameras & \raggedright Action space \& execution \tabularnewline
    \midrule
    \raggedright GR00T N1.7 & \raggedright \texttt{GR00T-N1.7-3B} + \texttt{Cosmos-Reason2-2B} & \raggedright 20,000 steps & \raggedright 640 global & \raggedright 3 (head, wrists) & \raggedright 14-D joint; chunk executed \tabularnewline
    \raggedright DM0 & \raggedright \texttt{DM0-base} + \texttt{clip-vit-large-patch14-336} & \raggedright 20,000 steps & \raggedright 32 global & \raggedright 3 (head, wrists) & \raggedright 14-D joint; chunk 50, full chunk \tabularnewline
    \raggedright ACT & \raggedright ImageNet \texttt{resnet18} (DETR-VAE) & \raggedright $\approx$20,000 steps (epoch-matched) & \raggedright 16 & \raggedright 3 (head, wrists) & \raggedright 14-D joint; chunk 50 (temporal agg.\ C1/C2; full chunk C3) \tabularnewline
    \raggedright Fast-WAM & \raggedright \texttt{Wan2.2-TI2V-5B} + \texttt{ActionDiT} & \raggedright 20,000 steps & \raggedright 8/GPU $\times$ 8 GPUs & \raggedright 3 (head, wrists) & \raggedright 14-D joint; horizon 32, replan 24 \tabularnewline
    \raggedright GigaWorld-Policy & \raggedright \texttt{Wan2.2-TI2V-5B-Diffusers} (\texttt{model\_ema.pt}) & \raggedright 20,000 steps & \raggedright ZeRO-2 default & \raggedright 3 (head, wrists) & \raggedright 14-D joint; chunk 28, execute 25 \tabularnewline
    \raggedright X-VLA & \raggedright \texttt{X-VLA-Pt} (\texttt{domain\_id=6}) & \raggedright 20,000 iters & \raggedright 32/GPU & \raggedright 1 (head) & \raggedright End-effector; step on C1, chunk on C2/C3 \tabularnewline
    \bottomrule
  \end{tabular}
  \caption{\textbf{Adapter recipes for the other six leaderboard policies} under audited XPolicyLab commit \texttt{\suppAuditCommit}; all six condition only on the latest observation at prediction time (\cref{tab:supp_adapters}).}
  \label{tab:supp_other_policies}
\end{table*}

\section{Collection statistics}
The collection record contains \suppCollectionEpisodes\ episodes: \suppCollectionTrain\ for training and \suppCollectionEval\ held out.
All \suppCollectionSplits\ task splits are marked complete.
\Cref{tab:supp_collection} reports the counts per task.
A final integrity audit covers \suppHandoffEpisodes\ episodes across \suppHandoffSplits\ splits and records \suppHandoffFailed\ failures.
When the assigned hand has no collision-free pose that shows a gesture clearly in the head camera, the other hand makes that gesture; this occurs in fewer than 2\% of episodes.
Three gesture types do not follow the assignment: the right hand always makes the shake gesture (\emph{Shake bottle}) and the amplitude gesture (\emph{Hammer swing}), and both hands make the gap gesture (\emph{Bimanual gap}).
The collection manifests record every candidate scene planned for a recorded episode: 21,802 scenes were tried for the \suppCollectionEpisodes\ episodes. A scene is rejected when the expert fails any checked answer, when the other hand would take over a gesture for some answers but not for others (93 scenes), or, on \emph{Open to fraction}, when a replay check fails (12 scenes). Acceptance ranges from 9.4\% on \emph{Bread into skillet} to 100\% on four C2 tasks (\cref{tab:supp_collection}).

\begin{table*}[t]
  \centering
  \scriptsize
\begin{tabular}{@{}llrrrr@{}}
\toprule
Cat. & Task & Train & Held out & Scenes tried & Accepted (\%) \\
\midrule
C1 & Hammer block & 150 & 120 & 1,296 & 20.8 \\
C1 & Hang mug & 150 & 120 & 2,667 & 10.1 \\
C1 & Place A left of B & 150 & 120 & 609 & 44.3 \\
C1 & Place A right of B & 150 & 120 & 614 & 44.0 \\
C1 & Bread into skillet & 150 & 120 & 2,882 & 9.4 \\
C1 & Mouse onto pad & 150 & 120 & 434 & 62.2 \\
C1 & Object onto scale & 150 & 120 & 2,309 & 11.7 \\
C1 & Object onto stand & 150 & 120 & 1,856 & 14.5 \\
C1 & Phone onto stand & 150 & 120 & 723 & 37.3 \\
C2 & Insert batteries & 150 & 120 & 294 & 91.8 \\
C2 & Rank blocks & 150 & 120 & 270 & 100.0 \\
C2 & Cover blocks & 150 & 120 & 279 & 96.8 \\
C2 & Blocks to mat and back & 150 & 120 & 273 & 98.9 \\
C2 & Press buttons & 150 & 120 & 270 & 100.0 \\
C2 & Put back block & 150 & 120 & 270 & 100.0 \\
C2 & Rearrange blocks & 150 & 120 & 270 & 100.0 \\
C2 & Swap T-blocks & 150 & 120 & 501 & 53.9 \\
C2 & Swap blocks & 150 & 120 & 316 & 85.4 \\
C3 & Align object & 150 & 120 & 323 & 83.6 \\
C3 & Bimanual gap & 150 & 120 & 575 & 47.0 \\
C3 & Clear circled & 150 & 120 & 327 & 82.6 \\
C3 & Hammer swing & 150 & 120 & 863 & 31.3 \\
C3 & Open to fraction & 150 & 120 & 554 & 48.7 \\
C3 & Rotate sign & 150 & 120 & 330 & 81.8 \\
C3 & Stack by height & 150 & 120 & 689 & 39.2 \\
C3 & Shake bottle & 150 & 120 & 564 & 47.9 \\
C3 & Route around obstacle & 150 & 120 & 1,444 & 18.7 \\
\bottomrule
\end{tabular}
   \caption{\textbf{Collected episodes per task.} Recorded training and held-out episodes, candidate scenes tried, and acceptance rates (accepted over tried, training and held out together) per task. Held out denotes the complete recorded evaluation split, before selecting the policy evaluation episodes.}
  \label{tab:supp_collection}
\end{table*}

\section{Answer prediction details}
\label{sec:supp_probes}
\paragraph{Pretrained encoder.}
Predictors trained on the 150 demonstrations of each task read the pretrained image encoder of \pizerofive on the three keyframes.
With slot and entity identifiers as labels, 5 of 9 tasks passed.
These identifiers name objects that change screen position between episodes, so after seeing this result we relabeled the three C1 tasks and \emph{Rank blocks}, which had failed, by screen position; at the same threshold and on the same held-out episodes, two more passed.
This change is post hoc, and the resulting 7 of 9 mixes the two label types.
On \emph{Bread into skillet} and \emph{Phone onto stand}, this fixed predictor (three concatenated keyframes, logistic classifier) stays below the threshold, although a variant on differences from the hand-free frame, which \pizerofive does not receive, passes; because a failed prediction does not show that the information is absent, we rely on predictions from the trained \emph{+KF} encoder for these tasks (\cref{tab:supp_probe_kf}).

\paragraph{Fitting.}
Every predictor fits PCA (32 components) and the classifier on the 150 training episodes only, choosing the logistic regularization by three-fold cross-validation within them; evaluation features and labels never enter fitting. Permutation baselines repeat the full fitting with shuffled training labels. The 120 held-out episodes contain the 60 policy evaluation episodes.

\paragraph{Labels and threshold.}
The threshold (accuracy at least 20 points above chance, and a lower confidence bound above the maximum of three label-permutation runs) was fixed before the first run. \Cref{tab:supp_pretrained_probes} reports every task in both runs of the fixed three-keyframe logistic predictor. Position classes are not balanced on these episodes (largest class 42\%), which the \emph{+KF} encoder predictor corrects by scoring class-balanced accuracy.

\begin{table*}[t]
  \centering
  \scriptsize
\begin{tabular}{@{}llccc@{}}
\toprule
Task & Label & Accuracy [95\% CI] & Perm. max & Pass \\
\midrule
Hammer block & Identity & 32.8 [24.7, 41.1] & 37.5 & No \\
Hammer block & Position & 85.3 [78.9, 91.1] & 41.7 & Yes \\
Bread into skillet & Identity & 32.8 [24.7, 41.4] & 37.5 & No \\
Bread into skillet & Position & 42.2 [34.2, 50.8] & 45.8 & No \\
Phone onto stand & Identity & 31.4 [23.9, 39.2] & 35.0 & No \\
Phone onto stand & Position & 46.9 [38.3, 55.6] & 40.0 & No \\
Rank blocks & Identity & 11.7 [6.1, 18.1] & 20.8 & No \\
Rank blocks & Position & 100.0 [100.0, 100.0] & 14.2 & Yes \\
Cover blocks & Identity & 100.0 [100.0, 100.0] & 14.2 & Yes \\
Swap T-blocks & Identity & 100.0 [100.0, 100.0] & 35.0 & Yes \\
Clear circled & Identity & 98.3 [95.8, 100.0] & 22.5 & Yes \\
Open to fraction & Identity & 98.1 [95.3, 100.0] & 35.8 & Yes \\
Route around obstacle & Identity & 100.0 [100.0, 100.0] & 58.3 & Yes \\
\bottomrule
\end{tabular}
   \caption{\textbf{Prediction from the pretrained encoder with both label types.} Each row uses the fixed concatenated keyframes and logistic classifier (\texttt{head\_k3/logistic}). Accuracy is plain accuracy; intervals and pass flags are the bootstrap intervals recorded directly in the source probe output (giving $[100.0, 100.0]$ at 120/120 rather than the $[96.9, 100.0]$ Wilson boundary interval used in the main tables). Perm.\ max is the maximum accuracy across the label-permutation runs. Identity labels are available for all diagnostic tasks; position labels were run only on the failed C1 tasks and \emph{Rank blocks}. All rates are percentages.}
  \label{tab:supp_pretrained_probes}
\end{table*}

\paragraph{Predicting the answer from the scene.}
Training and held-out episodes come from disjoint scenes, and each result averages three seeds. The first run of the simulator-parameter predictor reached 99.4, 79.4, and 90.6\% on C1 because the object named \texttt{hammer}, \texttt{bread}, or \texttt{phone} is always the target; a policy never sees these names. With the same poses anonymized and sorted by position, no task passes: 0 of 9 on the diagnostic subset, and 0 of 27 for raw pixels, crops, and anonymized poses. Pretrained features, tested with the logistic classifier only, also pass on 0 of 27 tasks. \Cref{tab:supp_blind} reports the best input and classifier per task after class-balanced rescoring, including anonymized poses.

\paragraph{Prospective check on C1.}
Before fitting, we fixed frames 48, 66, and 130, screen-position labels, the logistic classifier, and the threshold for the six C1 tasks outside the diagnostic subset, which had never been tested. Class-balanced accuracy: Hang mug 75.8\% (passes), Object onto scale 52.2\%, Object onto stand 51.1\%, Mouse onto pad 46.0\%, Place A left of B 45.4\%, Place A right of B 39.4\%; chance 33.3\%, threshold 53.3\%. Only \emph{Hang mug} passes, so the 7 of 9 above does not extend to the other C1 tasks.

\begin{table*}[h]
  \centering
\begingroup\scriptsize\setlength{\tabcolsep}{3pt}
\begin{tabular}{@{}lllcccc@{}}
\toprule
Cat. & Task & Best input/classifier & BA [95\% CI] & Chance & Pass & Label \\
\midrule
C1 & Hammer block & pretrained/L & 38.9 [31.5, 46.7] & 33.3 & No & P \\
C1 & Hang mug & pixels/L & 43.3 [34.7, 51.9] & 33.3 & No & A \\
C1 & Place A left of B & pixels/T & 35.3 [27.8, 43.3] & 33.3 & No & A \\
C1 & Place A right of B & anon/T & 36.7 [29.2, 44.4] & 33.3 & No & A \\
C1 & Bread into skillet & pixels/L & 39.3 [32.0, 46.8] & 33.3 & No & P \\
C1 & Mouse onto pad & anon/L & 35.8 [27.5, 44.2] & 33.3 & No & A \\
C1 & Object onto scale & anon/L & 36.1 [27.8, 44.7] & 33.3 & No & A \\
C1 & Object onto stand & anon/L & 32.5 [24.7, 40.8] & 33.3 & No & A \\
C1 & Phone onto stand & crops/T & 40.8 [32.3, 49.2] & 33.3 & No & P \\
C2 & Insert batteries & anon/L & 25.0 [25.0, 25.0] & 25.0 & No & A \\
C2 & Rank blocks & anon/L & 16.7 [16.7, 16.7] & 16.7 & No & P \\
C2 & Cover blocks & anon/L & 16.7 [16.7, 16.7] & 16.7 & No & A \\
C2 & Blocks to mat and back & anon/L & 9.2 [4.9, 13.5] & 5.6 & No & A \\
C2 & Press buttons & crops/L & 51.7 [42.5, 60.8] & 50.0 & No & A \\
C2 & Put back block & anon/L & 8.3 [8.3, 8.3] & 8.3 & No & A \\
C2 & Rearrange blocks & anon/L & 5.6 [5.6, 5.6] & 5.6 & No & A \\
C2 & Swap T-blocks & pixels/L & 40.3 [31.7, 48.9] & 33.3 & No & A \\
C2 & Swap blocks & anon/T & 40.6 [32.5, 48.9] & 33.3 & No & A \\
C3 & Align object & pixels/T & 12.2 [7.2, 17.5] & 8.3 & No & A \\
C3 & Bimanual gap & pretrained/L & 22.2 [15.8, 29.2] & 16.7 & No & A \\
C3 & Clear circled & crops/T & 30.6 [23.6, 38.3] & 25.0 & No & A \\
C3 & Hammer swing & anon/T & 21.1 [14.4, 28.3] & 16.7 & No & A \\
C3 & Open to fraction & crops/T & 51.7 [43.1, 60.3] & 50.0 & No & A \\
C3 & Rotate sign & pixels/T & 10.8 [6.4, 15.8] & 8.3 & No & A \\
C3 & Stack by height & anon/L & 40.8 [31.9, 49.4] & 33.3 & No & A \\
C3 & Shake bottle & pixels/T & 9.4 [4.7, 14.4] & 8.3 & No & A \\
C3 & Route around obstacle & crops/T & 57.8 [49.4, 65.8] & 50.0 & No & A \\
\midrule
\multicolumn{7}{@{}l}{\textit{Position labels, other C1 tasks}} \\
C1 & Hang mug & crops/T & 38.2 [30.7, 46.5] & 33.3 & No & P \\
C1 & Place A left of B & pixels/T & 34.7 [27.2, 42.3] & 33.3 & No & P \\
C1 & Place A right of B & pixels/L & 37.8 [29.6, 46.1] & 33.3 & No & P \\
C1 & Mouse onto pad & anon/T & 38.4 [31.0, 46.0] & 33.3 & No & P \\
C1 & Object onto scale & anon/T & 33.1 [26.4, 40.0] & 33.3 & No & P \\
C1 & Object onto stand & pretrained/L & 38.4 [31.0, 45.8] & 33.3 & No & P \\
\bottomrule
\end{tabular}
\endgroup
   \caption{\textbf{Predicting the answer from the scene on all 27 tasks.} For each task, the input and classifier with the highest class-balanced accuracy (BA), averaged over three seeds, with a 95\% interval from resampling evaluation episodes within label strata; suffix L: logistic, T: ExtraTrees. Label P: screen position; A: answer or slot identity. The bottom block reruns the six other C1 tasks with position labels after the main results. Pass: whether any input and classifier passes the threshold; none does. Zero-width intervals arise when a predictor outputs a single class.}
  \label{tab:supp_blind}
\end{table*}

\paragraph{Exploratory analyses.}
The first run also covered differences from the hand-free frame and two classifiers; \pizerofive does not receive this input, and on \emph{Bread into skillet} and \emph{Phone onto stand} it passes only under the post hoc labels. A relative predictor, designed after seeing the failures on C1, compares hand geometry in pixels with candidate positions taken from the simulator; it uses information \pizerofive does not receive, so it is not evidence about that policy. \Cref{tab:supp_relative_probe} reports this predictor and its hand-free control. All tasks pass with the relative predictor; none of their hand-free controls passes.

\begin{table*}[t]
  \centering
  \scriptsize
\begin{tabular}{@{}llccc@{}}
\toprule
Task & Input & Accuracy [95\% CI] & Perm. max & Pass \\
\midrule
Hammer block & Relative & 96.7 [93.1, 99.4] & 48.3 & Yes \\
Hammer block & Hand-free & 36.7 [25.0, 48.3] & 39.2 & No \\
Bread into skillet & Relative & 92.5 [87.5, 96.7] & 40.8 & Yes \\
Bread into skillet & Hand-free & 35.6 [27.5, 43.3] & 33.3 & No \\
Phone onto stand & Relative & 90.8 [85.8, 95.3] & 42.5 & Yes \\
Phone onto stand & Hand-free & 33.9 [25.0, 42.8] & 36.7 & No \\
\bottomrule
\end{tabular}
   \caption{\textbf{Exploratory relative predictor and hand-free control.} A shared candidate classifier uses local image features, hand geometry, and simulator candidate positions. The control repeats the hand-free frame and zeros the hand features and geometry. Both use position labels and the same held-out episodes. Accuracy is plain accuracy; intervals and pass flags follow the stored results. Perm.\ max is the maximum label-permutation accuracy. All rates are percentages.}
  \label{tab:supp_relative_probe}
\end{table*}

\paragraph{Prediction from the \emph{+KF} encoder.}
The pre-registered screen for decodable but unused information (the predictor's lower bound above the policy's upper bound on the same episodes) is met on \emph{Rank blocks} alone; there, \emph{Language} is about as accurate as \emph{+KF} on jointly covered episodes (33 and 34 of 42), so the screen does not single out gesture decoding as the source of the gap.
Labels, classifier, and threshold were frozen before this predictor ran on any \emph{+KF} model. A smoke test on \emph{Bread into skillet} with standard-input weights was seen before the freeze and is excluded. \Cref{tab:supp_probe_kf}(a) reports both plain and class-balanced accuracy on the same full held-out set; panel (b) reports plain accuracy on the policy's covered episodes.
\section{Broader impact}
\bench uses rendered hands in simulation and involves no human participants or personal data.
Policies that act on gestures could let people without technical training direct robots; because a misread gesture leads directly to a wrong physical action, such policies need safety validation on real robots before deployment.
\fi

\end{document}